\documentclass[letterpaper,journal]{IEEEtran}
\usepackage{amsmath,amsfonts}
\usepackage{amssymb}
\usepackage{array}
\usepackage[caption=false,font=normalsize,labelfont=sf,textfont=sf]{subfig}
\usepackage{textcomp}
\usepackage{stfloats}
\usepackage{cuted}
\usepackage{url}
\usepackage{verbatim}
\usepackage{graphicx}
\usepackage{booktabs,tabularx,array}
\usepackage[table]{xcolor}
\definecolor{evalgroup}{HTML}{E7EDF3}
\usepackage{cite}
\usepackage{xcolor}
\definecolor{categoryExploration}{RGB}{229,235,241}
\definecolor{categoryIndependent}{RGB}{248,241,229}
\definecolor{categoryCooperative}{RGB}{230,239,231}
\newcommand{\categorycell}[2]{%
  \begingroup\setlength{\fboxsep}{0pt}%
  \colorbox{#1}{\makebox[1.03in][l]{\hspace{2pt}\rule[-2.4pt]{0pt}{8.8pt}#2}}%
  \endgroup}
\usepackage{mathtools}

\usepackage{amsthm}
\theoremstyle{plain}

\theoremstyle{remark}

\usepackage{bbm}
\usepackage{booktabs}
\usepackage{booktabs}
\usepackage{makecell}
\usepackage{multirow}
\usepackage{amsfonts}
\usepackage{amsmath}
\usepackage{bm}
\usepackage{tabularx}
\usepackage{pifont}
\usepackage{hyperref}
\usepackage{xcolor}
\definecolor{urlblue}{RGB}{0,70,180}

\hypersetup{
    colorlinks=true,
    urlcolor=blue,
    linkcolor=black,
    citecolor=black
}

\newcommand{\cmark}{\ding{51}} 
\newcommand{\xmark}{\ding{55}} 
\newcolumntype{Y}{>{\centering\arraybackslash}X}
\newcolumntype{L}[1]{>{\raggedright\arraybackslash}p{#1}}

\makeatletter
\newcommand{\inlinecaptionof}[1]{\def\@captype{#1}\caption}
\makeatother
\begin{document}
\bstctlcite{coseek-ieee-reference-style}

\title{CoSeek: Belief-Guided Regional Coordination for Decentralized Multi-Robot Target Search under Limited Communication}

\author{Zihao Mao, Yunkai Li, Siyuan Chen, Guo Chen, Jinhao Huang,
Yi Yang, Mengyin Fu, and Wenjie Song\textsuperscript{*}%
\thanks{Zihao Mao, Yunkai Li, Siyuan Chen, Guo Chen, Jinhao Huang, Yi Yang, Mengyin Fu, and Wenjie Song are with School of Automation, Beijing Institute of Technology, Beijing, China. (Corresponding Author: Wenjie Song, songwj@bit.edu.cn)}}

\markboth{}{}


\maketitle

\begin{strip}
\vspace{-3.7\baselineskip}
\centering
\includegraphics[width=\textwidth]{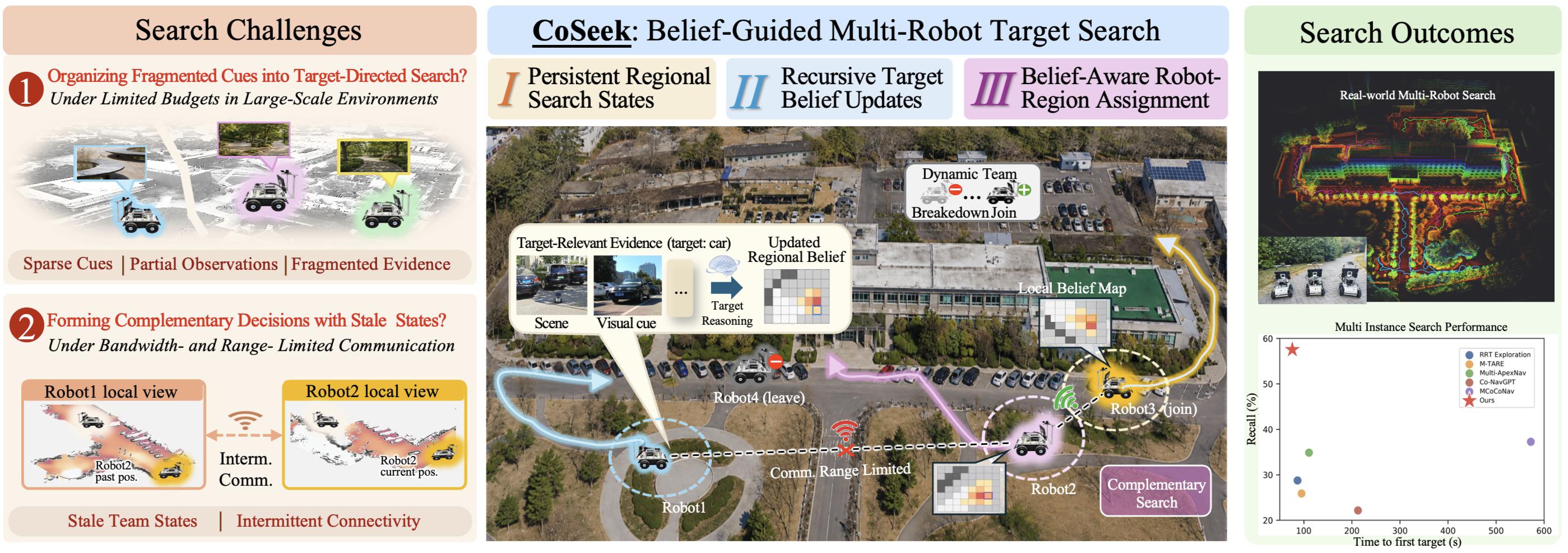}
\inlinecaptionof{figure}{Overview of CoSeek for decentralized multi-robot target search under limited communication. Fragmented target evidence and inconsistent local search states challenge target-directed and complementary search (left). CoSeek addresses these challenges through persistent regional search states, recursive target belief updates, and belief-guided robot–region assignment, supported by opportunistic information exchange (center). Real-world deployment and comparative multi-instance search performance are illustrated on the right. Project page:
\protect\url{https://coseek-project.github.io/}.}
\label{fig:fig1}
\vspace{-0.5\baselineskip}
\end{strip}

\begin{abstract}
Efficient multi-robot target search in large-scale unknown environments requires continuous integration of fragmented target evidence and coordination of search effort. However, communication constraints delay evidence exchange, leaving robots with divergent assessments of evolving regional search values and hindering complementary search.
To address this challenge, we present CoSeek, a fully decentralized framework coupling persistent regional belief reasoning with distributed search coordination.
To organize spatially and temporally distributed search information, we introduce Target Search Regions (TSRs) that associate accumulated target evidence with exploration progress, providing persistent and compact units for information exchange and coordination.
To continually refine regional target beliefs, we formulate a recursive model combining scene-conditioned priors and far-field visual cues beyond the geometric map, while discounting beliefs as unsuccessful search coverage accumulates.
To mitigate belief discrepancies, robots opportunistically exchange TSR states and integrate evidence according to its role in belief inference.
To sustain complementary search despite inconsistent local states, each robot independently performs belief-guided team allocation, using asynchronously available assignment information to resolve potential decision conflicts.
Extensive experiments across large-scale outdoor environments, standard indoor benchmarks, and real-world deployments demonstrate improved target discovery and sustained coordination under changing connectivity and team membership. In large-scale search with communication range limited to 20m, CoSeek retains 89.0\% of recall of the full-communication baseline while transmitting only 14.8\% of the data.
\end{abstract}

\begin{IEEEkeywords}
Multi-robot target search, distributed robot systems, belief reasoning, limited communication.
\end{IEEEkeywords}

\section{Introduction}
\label{sec:introduction}

\IEEEPARstart{M}{ulti-robot} target search derives its efficiency from spatial parallelism, allowing multiple robots to search large-scale unknown environments concurrently~\cite{senanayake2016search,hollinger2009efficient,zhou2023racer}.
In practical deployments, however, communication is often limited
in range or bandwidth, making continuous information exchange
difficult to maintain, particularly as robots disperse into different
regions~\cite{gao2022meeting,bayer2026lowbandwidth,bi2026urge}.
Each robot must therefore make search decisions primarily based on
its own local observations and intermittently received teammate
information. As their local views diverge, individually reasonable
decisions may repeatedly direct multiple robots toward the same or
nearby regions, gradually eroding the benefits of spatial parallelism.
The key challenge is therefore to sustain target-directed and
complementary search without relying on continuous synchronization
of team knowledge.

Target search depends on both exploration progress and the region-level search value for the queried target. Robots must exploit environmental semantics and target-related cues
to infer likely target regions and revise their beliefs as new
observations and search outcomes become available. Such evidence accumulates across robots, time, and viewpoints,
while intermittent communication may leave robots with inconsistent regional value assessments and outdated teammate assignments.
As summarized in Table~\ref{tab:capability_comparison}, existing studies have advanced target reasoning, multi-robot search, and communication-constrained coordination from different perspectives.
A key challenge, however, is to exploit search evidence
acquired asynchronously across robots while coordinating
their search effort based on locally evolving, potentially
inconsistent assessments of regional search value.

To address this challenge, we present CoSeek, a fully decentralized framework for multi-robot target search in large-scale unknown environments under limited communication. CoSeek couples persistent regional belief reasoning with distributed search coordination. This design centers on three interrelated questions.

\textbf{1) Task-Oriented Search-State Abstraction: How Can Distributed Search Information Be Retained and Reused?} 
Dense geometric or semantic maps can retain detailed spatial information over time~\cite{chaplot2020semexp,yokoyama2024vlfm}.
However, such fine-grained representations often contain more information than is required for region-level search decisions, and directly exchanging these maps can incur substantial communication overhead. Existing multi-robot exploration methods employ region-based representations to reduce the cost of information exchange~\cite{zhou2023racer,bi2026urge,cao2023mtare}.
For target search, however, a regional representation must not only characterize exploration progress but also retain accumulated evidence relevant to target reasoning. 
Previously acquired target-related cues and search outcomes support subsequent regional-value assessment and, when shared, can complement other robots’ observations of under-observed regions; a compact representation must therefore preserve such evidence for reuse and integration across time and robots.
To this end, we introduce Target Search Regions (TSRs), each of which separately maintains accumulated target evidence and evolving exploration opportunities, providing a compact and persistent search state for continual belief reasoning, asynchronous evidence integration, and distributed task allocation.

\textbf{2) Target-Directed Belief Reasoning and Integration: How Can
Distributed Search Evidence Continually Refine Target Beliefs?}
Existing semantic navigation methods exploit semantic associations between the environment and the target to identify promising search regions~\cite{chaplot2020semexp,yokoyama2024vlfm,zhou2023esc}.
Semantic relevance alone, however, is insufficient to capture how the likelihood of target presence evolves throughout the search.
In large-scale unknown environments, far-field visual cues can provide
prospective evidence for potential search regions before the relevant
objects can be reliably localized, whereas accumulating evidence from
unsuccessful searches should progressively weaken previously established
target beliefs, even when further exploration opportunities remain within the region. 
Different robots often provide complementary evidence for the same region. Integrating such distributed evidence under intermittent communication is essential for refining local target belief estimates and mitigating discrepancies in regional search value assessments across robots, thereby supporting sustained cooperative search. 
To this end, we formulate a recursive regional target belief model within a generalized Bayesian framework.
Scene-conditioned priors, far-field visual evidence, and negative
search evidence are maintained separately, exchanged when communication
becomes available, and integrated according to their distinct roles
in belief inference.

\textbf{3) Belief-Guided Distributed Coordination: How Can
Complementary Team Search Be Sustained under Inconsistent Local Search States?}
Existing multi-robot exploration methods coordinate team search behavior through region allocation~\cite{zhou2023racer,bi2026urge,cao2023mtare}.
Under intermittent communication, however, regional search values evolve locally, and previously received teammate assignments may no longer reflect their ongoing search activities. Maintaining complementary search therefore requires robots to account for mutual task dependencies without relying on globally consistent search states.
To this end, we develop a belief-guided, distributed robot--TSR assignment method. Each robot independently constructs a locally coupled assignment problem for currently connected teammates, while retaining the latest commitments of disconnected teammates as soft coordination constraints. By coupling integrated regional beliefs with asynchronously available teammate assignments, robots adapt their search decisions to evolving local knowledge and communication connectivity.

The main contributions of this work are summarized as follows:

\begin{itemize}

\item \textbf{Fully Decentralized Target Search Framework.}
We present CoSeek, a multi-robot target search framework for large-scale unknown environments. It supports sustained
target search within limited budgets and accommodates intermittent communication and changes in team membership without requiring continuous synchronization of global states.

\item \textbf{Persistent Regional Search-State Representation.}
We introduce a TSR-based task-level state representation that
links target evidence acquired by different robots across space and time, together with search progress, to regional units with stable spatial identities, enabling persistent maintenance, compact exchange, and coordinated use of search knowledge.

\item \textbf{Recursive Regional Target Belief Reasoning and Integration.}
We formulate a regional target belief model within a generalized
Bayesian framework, unifying the recursive updating and asynchronous
cross-robot integration of scene-conditioned priors, far-field visual
cues, and negative search evidence to continually refine target-directed
search priorities and mitigate discrepancies in regional search value
assessments across robots.

\item \textbf{Belief-Guided Distributed Coordination.}
We develop a distributed robot--TSR assignment method that couples
regional target beliefs with asynchronously available team assignment
information, enabling each robot to independently make coordinated
search decisions based on partially inconsistent local search states
and promoting sustained complementary search under changing
communication conditions.

\end{itemize}

CoSeek is systematically evaluated on standard indoor benchmarks,
in large-scale outdoor simulation environments, and on real-world
multi-robot platforms. Experiments cover single- and multi-instance
search, varying communication conditions and team sizes, and changes
in team membership. The developed outdoor simulation environments,
evaluation protocols, and source code will be made publicly available
to support future research on multi-robot target search.

\begin{table*}[!t]
\centering
\caption{Comparison of representative target search and exploration methods.}
\label{tab:capability_comparison}
\scriptsize

\renewcommand{\cmark}{\ensuremath{\checkmark}}
\renewcommand{\xmark}{\ensuremath{\times}}
\renewcommand{\arraystretch}{1.5}
\setlength{\tabcolsep}{2.5pt}

\begin{tabularx}{\textwidth}{
@{}
>{\centering\arraybackslash}p{0.41\textwidth}
|
>{\hsize=1.30\hsize\centering\arraybackslash}X
|
>{\hsize=1.55\hsize\centering\arraybackslash}X
|
>{\hsize=0.62\hsize\centering\arraybackslash}X
>{\hsize=0.70\hsize\centering\arraybackslash}X
|
>{\hsize=0.83\hsize\centering\arraybackslash}X
@{}
}
\toprule

\multirow{2}{*}{\textbf{Representative Methods}}
&
\multirow{2}{*}{\textbf{Task}}
&
\multirow{2}{*}{\makecell{\textbf{Search}\\
                         \textbf{Guidance}}}
&
\multicolumn{2}{c|}{\textbf{Decentralization}}
&
\multirow{2}{*}{\makecell{\textbf{Limited}\\
                         \textbf{Comm.}}}
\\

\cmidrule(lr){4-5}

& & &
\textbf{State} &
\textbf{Decision} &
\\

\midrule

VLFM~\cite{yokoyama2024vlfm},
ApexNav~\cite{zhang2025apexnav}
(Semantic Value Mapping)
& ObjectNav
& Semantic relevance
& -- & -- & -- \\

IPPON~\cite{qu2024ippon},
BeliefMapNav~\cite{zhou2025beliefmapnav}
(Probabilistic Target Mapping)
& ObjectNav
& Local target belief
& -- & -- & -- \\

M-TARE~\cite{cao2023mtare},
URGE~\cite{bi2026urge}
(Region-Based Exploration)
& Exploration
& Geometric utility
& \cmark & \cmark & \cmark \\

Co-NavGPT~\cite{yu2023conavgpt}
(VLM Global Planning)
& ObjectNav
& Semantic reasoning
& \xmark & \xmark & \xmark \\

MCoCoNav~\cite{shen2025mcoconav}
(Multimodal CoT Collaboration)
& ObjectNav
& Semantic reasoning
& \xmark & \cmark & \xmark \\

DM$^3$-Nav~\cite{kashiri2026dm3nav}
(Intent-Based Coordination)
& Multi-Object Nav
& Distance-based
& \cmark & \cmark & \cmark \\

\midrule

\textbf{CoSeek (Ours)}
& Multi-Instance Search
& Integrated regional belief
& \cmark & \cmark & \cmark \\

\bottomrule
\end{tabularx}

\begin{minipage}{\textwidth}
\footnotesize
\vspace{2.2pt}
\textit{Note.}
\cmark\ and \xmark\ denote explicit support and no explicit
support, respectively; ``--'' indicates not applicable.
\textit{State decentralization} denotes independent state
maintenance without reliance on globally synchronized states.
\textit{Decision decentralization} denotes coordination without
a centralized planner.
\textit{Limited communication} denotes explicit support for
range-limited or intermittent communication.
\end{minipage}
\end{table*}

\section{Related Work}

\subsection{Semantic Object Search and Goal-Directed Navigation}
When the target is not directly observable, knowledge of the surrounding environment provides a basis for determining where to search. Early work on active visual object search~\cite{aydemir2013tro} exploited semantic associations
between places and objects to guide search in unknown environments.
SemExp~\cite{chaplot2020semexp} integrates semantic mapping with goal-oriented exploration, while PONI~\cite{ramakrishnan2022poni} and
PEANUT~\cite{zhai2023peanut} infer spatial potentials and
likely target locations from partially observed maps,
respectively.
The latter approaches exploit spatial and semantic regularities to guide exploration but generally rely on predefined semantic categories or task-specific training.

Pretrained vision-language and large language models have
extended object search to novel target categories~\cite{majumdar2022zson,gadre2023cows,kuang2024openfmnav}.
ESC~\cite{zhou2023esc} and L3MVN~\cite{yu2023l3mvn}
exploit commonsense associations between the queried target
and observed environmental semantics to guide exploration.
VLFM~\cite{yokoyama2024vlfm} constructs spatial value maps
from vision-language relevance for frontier selection.
VoroNav~\cite{wu2024voronav} employs topological structures
and visual descriptions for waypoint selection, while
SG-Nav~\cite{yin2024sgnav} uses hierarchical scene graphs
to support semantic reasoning over the explored environment.

Several studies further incorporate accumulated observations
into target estimation and search planning. SEEK~\cite{ginting2024seek} employs relational semantic knowledge and prior spatial layouts for probabilistic
object search.
IPPON~\cite{qu2024ippon} combines Bayesian object probability
mapping with commonsense-guided informative path planning,
whereas BeliefMapNav~\cite{zhou2025beliefmapnav} estimates
spatial target beliefs using hierarchical semantic priors
and visibility feedback.
ApexNav~\cite{zhang2025apexnav} and AECNav~\cite{liu2026aecnav} exploit target-centric semantic memory and object-level evidence consolidation,
respectively, to improve the reliability of target identification.
Recent work also incorporates evidence uncertainty into target belief refinement and navigation planning~\cite{huang2026refbeliefnav}.

While the above studies primarily address object-goal
navigation for individual robots, sustained multi-instance search
requires regional target beliefs to be continually revised using
evidence acquired across time and robots. This motivates a
regional formulation that separately maintains different types
of search evidence for continual belief revision and distributed
coordination.

\subsection{Multi-Robot Exploration and Cooperative Target Search}

Effective coordination is essential for exploiting spatial
parallelism in multi-robot search.
Early multi-robot exploration methods combine
frontier-based exploration with map sharing~\cite{yamauchi1998frontier}.
Explicitly coordinating frontier assignments using exploration utility and
travel cost can further reduce redundant coverage~\cite{burgard2005coordinated}.
Region-based approaches further extend spatial coordination
to large-scale environments.
RACER~\cite{zhou2023racer} employs hierarchical space
decomposition and pairwise workload partitioning, while
M-TARE~\cite{cao2023mtare} coordinates exploration through
a coarse global representation.
URGE~\cite{bi2026urge} jointly optimizes travel cost and
exploration workload to promote spatially dispersed
exploration.
Although effective for environmental coverage, these methods
allocate tasks according to geometric exploration objectives
rather than regional search value for a queried semantic
target.

Cooperative target search further incorporates target
distributions and search history into search planning.
Representative approaches include probability-based
cooperative search planning~\cite{hollinger2009efficient,
goldhoorn2018searching,hollinger2015distributed}, multi-target search using
probability hypothesis density filters~\cite{dames2020distributed,
yousuf2024multiagent}, and time-potential-based search
for dynamic targets~\cite{li2025daptp}.
These approaches generally rely on task-specific target
and observation models, with limited consideration of
semantic associations between targets and their surroundings.

Foundation models have recently been employed to support
semantic reasoning in multi-robot navigation.
Co-NavGPT~\cite{yu2023conavgpt} employs a vision-language
model (VLM) for global frontier assignment, making
team coordination dependent on centralized planning
and global map aggregation.
MCoCoNav~\cite{shen2025mcoconav} performs high-level
reasoning on a per-robot basis while retaining a shared
semantic map.
Its reliance on repeated multistage VLM inference with
predefined prompts incurs considerable computational
overhead, posing challenges for low-latency replanning.
SAGR~\cite{wang2026sagr} uses a compact semantic area
graph for room-level task allocation. Its semantic search
experiments use a target-associated room type as a prior,
and an ablation evaluates search with this prior removed.

Decentralized semantic navigation has also been pursued
through explicit coordination mechanisms.
DM$^{3}$-Nav~\cite{kashiri2026dm3nav} maintains grid-level
semantic maps and object-instance memories for multimodal
goal matching.
When no matching target has been identified, frontier
selection relies on relative travel distances, without
explicitly exploiting target-related semantic associations
to prioritize unexplored regions.
GoalSwarm~\cite{james2026goalswarm} incorporates pixel-level
Bayesian semantic values into decentralized frontier
bidding, but relies on periodic map synchronization
under ideal communication conditions.
Both frameworks have been evaluated on indoor navigation tasks,
and DM$^{3}$-Nav also demonstrates real-world deployment.

For sustained multi-instance search, spatial dispersion
alone does not ensure effective target discovery, whereas
independent pursuit of promising regions may lead to
redundant search.
A key challenge is thus to couple evolving regional
target beliefs with team-level task allocation to promote
target-directed and complementary search within a limited
budget.

\subsection{Communication-Constrained Multi-Robot Cooperation}

Limited communication makes it difficult to maintain
a globally consistent environmental representation
across a robot team.
Collaborative mapping methods exchange spatial observations
or map descriptors to integrate environmental
information~\cite{dube2017multirobot}.
To reduce communication requirements, topological and
graph-based approaches retain compact representations
of environmental structure and
connectivity~\cite{zhang2022mrtopomap,bayer2021topological,
dong2024communication}, while regional abstractions
further enable the exchange of exploration states for
distributed task allocation~\cite{bi2026urge}.
Although these representations reduce the dependence
on detailed map exchange, the shared information
primarily serves geometric exploration and spatial
planning.

Communication constraints have also motivated
coordination strategies that exploit intermittent
connectivity.
Existing approaches establish communication opportunities
through rendezvous or pursuit strategies~\cite{gao2022meeting,
cao2023mtare}, select exchanges according to their
anticipated planning value~\cite{best2018planning}, or
perform task reallocation through asynchronous pairwise
interactions~\cite{zhou2023racer}.
Coordination can also be achieved using more limited
team information.
Bayer and Faigl~\cite{bayer2026lowbandwidth} infer visited
areas from received robot position histories to reduce
redundant exploration, whereas Bramblett and
Bezzo~\cite{bramblett2023epistemic} propagate beliefs
about disconnected teammates to support cooperative
coverage and task allocation.
Such information provides indications of where teammates
have explored or are likely to act, but does not directly
reflect changes in regional search value for a given
semantic target.

For multi-robot semantic search, information exchange
must additionally support target-related reasoning.
Several existing approaches rely on aggregated semantic
maps as a common information source for team
coordination~\cite{yu2023conavgpt,shen2025mcoconav}.
More recently, DM$^{3}$-Nav~\cite{kashiri2026dm3nav}
dispenses with global map aggregation through
opportunistic exchange of local semantic maps and
lightweight coordination messages.
Although this architecture accommodates intermittent
connectivity, environmental information exchange remains
map-based.

Beyond reducing communication overhead, sustained target
search requires exchanged information to remain useful for
subsequent reasoning and coordination. Exchanging only the
resulting search priorities can obscure their underlying evidence,
limiting the integration of information acquired across robots.
The challenge is therefore to continually integrate distributed
search evidence into evolving regional target beliefs and
coordinate search effort without relying on synchronized
team states.

Table~\ref{tab:capability_comparison} summarizes the
capabilities of representative methods with respect
to the considered multi-robot target search problem.

\section{Problem Formulation}
\label{sec:problem-formulation}

We consider decentralized multi-robot search for instances of a specified semantic target category in large-scale unknown environments under intermittent communication. 
Unlike coverage oriented exploration, semantic target search must also exploit scene and object related cues to prioritize regions likely to contain the target. Such evidence is acquired incrementally by different robots, and a region's search value evolves as new observations and search outcomes arrive. Intermittent communication makes this evidence asynchronous, leading to inconsistent environmental knowledge and complicating complementary search coordination. The objective is to maximize the number of distinct target instances discovered within a limited team search budget.

\subsection{Task and System Model}

Let $\mathcal{A}=\{1,\ldots,N\}$ denote the set of robots
that may participate in a search mission in an unknown
environment $\mathcal{W}\subset\mathbb{R}^2$. The set of
active robots, $\mathcal{A}_{\mathrm{act}}(t)\subseteq
\mathcal{A}$, may vary over the course of the mission.
Given a target category $c^\star$, let
$\mathcal T^\star(c^\star)=
\{\mathbf q_m\}_{m=1}^{M}\subseteq\mathcal W$
denote the set of target locations, where
$\mathbf q_m$ is the position of the $m$-th
instance and $M$ is the unknown number of instances.
The targets are assumed stationary, with neither
the environment geometry nor the target locations
known a priori.
Each robot acquires geometric and semantic
observations through onboard LiDAR and cameras.
Let $\mathbf p_a(t)$ denote the position of
robot $a$ in a shared global coordinate frame,
and let $\mathbf z_a(t)=
(\mathbf z_a^g(t),\mathbf z_a^s(t))$
denote its observation at time $t$, comprising
geometric and semantic components, respectively.

Inter-robot communication is range-limited and
intermittent. Robots exchange information when
communication is available and retain received
information across disconnections.
The information available to robot $a$ at time
$t$ is represented by
\begin{equation}
\label{eq:local-information}
\mathcal I_a(t)
=
\bigl(
\mathcal Z_a(0:t),
\mathcal C_a^{\mathrm{rx}}(t)
\bigr),
\end{equation}
where $\mathcal Z_a(0:t)$ denotes its local
observation and execution history, and
$\mathcal C_a^{\mathrm{rx}}(t)$ comprises
teammate information received and retained up
to time $t$.
Each robot maintains its own environmental
representation based on $\mathcal I_a(t)$.

\subsection{Search Objective and Constraints}

Let $\mathcal T_a^{\mathrm{conf}}(t)\subseteq
\mathcal T^\star(c^\star)$ denote the locations
of target instances confirmed by robot $a$
through its own observations up to time $t$.
An instance is confirmed when it is observed
within a distance $r_{\mathrm{conf}}$ of the
robot and correctly identified as belonging to
category $c^\star$.
The team-level discovery set is defined as
\begin{equation}
\label{eq:team-confirmed-targets}
\mathcal T^{\mathrm{conf}}(t)
=
\bigcup_{a\in\mathcal A}
\mathcal T_a^{\mathrm{conf}}(t),
\end{equation}
such that each physical instance contributes
at most once to the search reward.
Let $D_a(t)$ denote the cumulative travel
distance of robot $a$, $D_{\max}$ the team
travel budget, and $T$ the mission termination
time.
The problem is to determine a set of
decentralized search policies
$\Pi=\{\pi_a\}_{a\in\mathcal A}$
that maximize the expected number of distinct
target discoveries subject to the team travel
budget:
\begin{equation}
\label{eq:problem-objective}
\begin{aligned}
\max_{\Pi}\quad&
\mathbb E_{\Pi}\!\left[
\left|\mathcal T^{\mathrm{conf}}(T)\right|
\right]\\
\mathrm{s.t.}\quad&
\sum_{a\in\mathcal A}D_a(T)
\leq D_{\max},\\
&u_a(t)=\pi_a\!\left(\mathcal I_a(t)\right),\\
&\forall a\in\mathcal{A}_{\mathrm{act}}(t),\quad 0\leq t<T,
\end{aligned}
\end{equation}
where $u_a(t)$ denotes the search action selected by
robot $a$ at decision instant $t$. The travel budget is
imposed at the mission level and is not explicitly
tracked by individual robots. The shared budget and
nonadditive discovery reward couple the search decisions
of individual robots. The marginal value of a search
action thus depends on both evolving target evidence and
the search progress of other robots, which must be
assessed under incomplete and asynchronously updated
information.

\section{Method}

\begin{figure*}[!t]
\centering
\includegraphics[width=1.95\columnwidth]{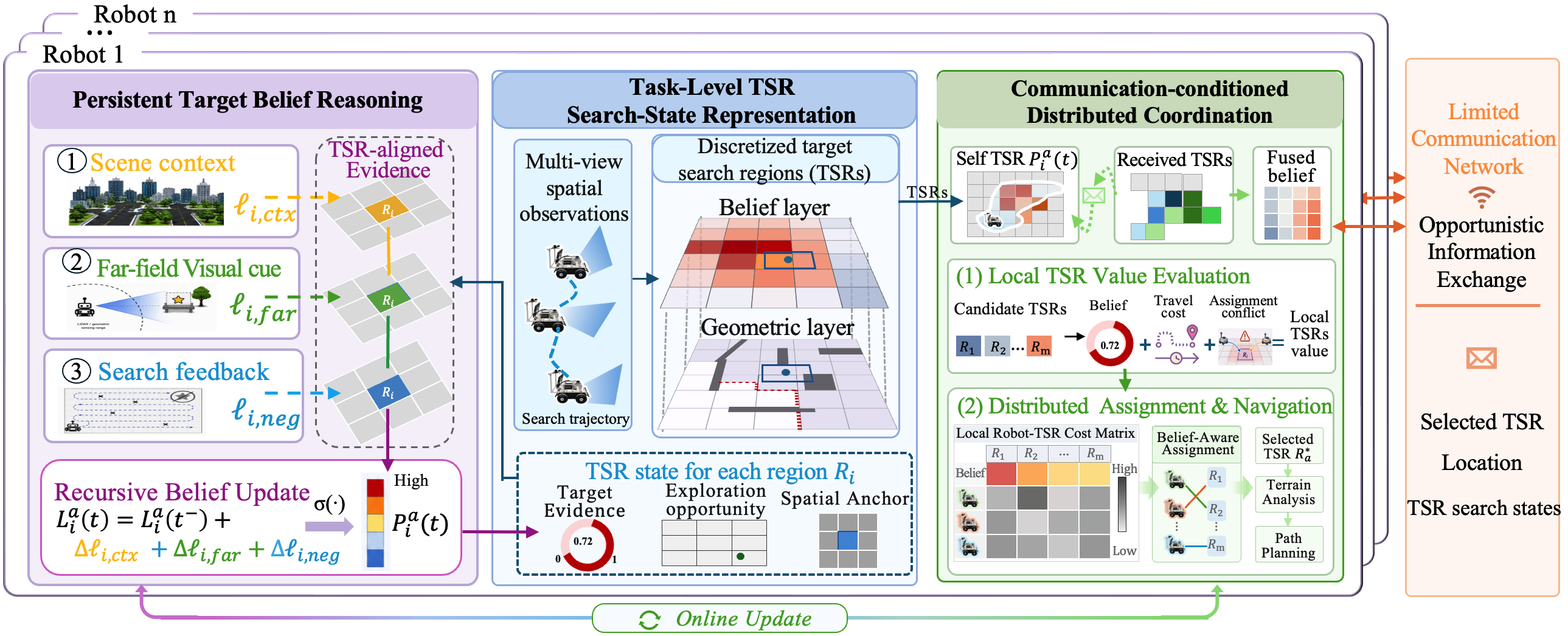}
\caption{Overview of the proposed communication-constrained multi-robot target-search framework. Scene context, far-field visual cues, and search outcomes are recursively integrated to infer regional target beliefs, which are maintained in persistent TSRs providing compact geometric and semantic summaries of the search space. Under intermittent communication, robots asynchronously exchange and integrate source-wise TSR evidence and teammate coordination states. The resulting local team views support belief-guided robot–TSR assignment by jointly considering regional target beliefs, robot-dependent access costs, and teammate commitments. Assigned TSRs define local navigation goals, while execution feedback drives subsequent belief and assignment updates.}
\label{fig:system_framework}
\end{figure*}

\subsection{Overall Framework}
As illustrated in Fig.~\ref{fig:system_framework},
the proposed framework centers on a persistent
regional search-state representation that unifies
target belief inference and distributed coordination
under intermittent communication.
The search space is organized into target search
regions (TSRs), each maintaining target evidence
and exploration opportunities separately
(Section~\ref{sec:tsr-representation}).
Scene context, far-field visual cues, and unsuccessful
search outcomes are incorporated within a generalized
Bayesian formulation, allowing regional beliefs to be
recursively revised as search progresses
(Section~\ref{sec:regional-belief}).

Robots opportunistically exchange source-specific
TSR states and integrate the underlying evidence
components, rather than the inferred beliefs,
to accommodate asynchronous and potentially
overlapping observations
(Section~\ref{sec:tsr-state-fusion}).
The integrated regional beliefs, robot-dependent
access costs, and retained teammate commitments
jointly inform distributed TSR assignment
(Section~\ref{sec:complementary-search}).
Each robot executes its own assignment, with
subsequent observations and search outcomes
feeding back into regional belief revision and
task reassignment.

\subsection{Task-Oriented Search-State Representation}
\label{sec:tsr-representation}
The search space is represented at the region level to provide a consistent spatial basis for evidence accumulation
and distributed task allocation. Each region, termed a target search region (TSR), maintains two distinct types
of information: accumulated target evidence and current exploration opportunities.

Specifically, the search space is partitioned into nonoverlapping square regions with a fixed side length
$\ell$. Given a shared indexing origin $\mathbf o$, the TSR containing a position $\mathbf p\in\mathbb R^2$
is indexed by
\begin{equation}
\label{eq:tsr-spatial-index}
\boldsymbol{\kappa}(\mathbf p)
=
\left\lfloor
\frac{\mathbf p-\mathbf o}{\ell}
\right\rfloor,
\end{equation}
where the floor operation is applied elementwise.
Each TSR $R_i$ is identified by its discrete index
$\boldsymbol{\kappa}_i$, with a fixed spatial anchor
$\mathbf c_i=
\mathbf o+\ell(\boldsymbol{\kappa}_i+
\frac{1}{2}\mathbf 1)$.
Under a common metric reference frame, this indexing scheme establishes spatial correspondences across robots.
TSR states are instantiated on demand and retained throughout the search.

For a given target query, robot $a$ maintains a
regional search state for each instantiated TSR $R_i$:
\begin{equation}
\label{eq:tsr-state}
\mathbf Z_i^a(t)
=
\left(
\mathbf c_i,\,
\boldsymbol{\ell}_i^a(t),\,
n_i^a(t)
\right),
\end{equation}
where $\mathbf c_i$ denotes the fixed spatial anchor,
$\boldsymbol{\ell}_i^a(t)$ represents the persistent
target-evidence state, and $n_i^a(t)$ characterizes
the current regional exploration opportunity.
The target-evidence state is defined as
\begin{equation}
\label{eq:tsr-evidence-state}
\boldsymbol{\ell}_i^a(t)
=
\left[
\ell_{i,\mathrm{ctx}}^a(t),\,
\ell_{i,\mathrm{far}}^a(t),\,
\ell_{i,\mathrm{neg}}^a(t)
\right]^{\mathsf T},
\end{equation}
where the three components encode the scene-conditioned
prior, far-field visual evidence, and negative search
evidence, respectively, in the log-odds domain.
These components are maintained separately and updated
as new observations and search outcomes become available.
The regional target-presence belief $P_i^a(t)$ is
inferred from the maintained evidence state, as detailed
in Section~\ref{sec:regional-belief}.
Confirmed target instances are maintained in
$\mathcal T_a^{\mathrm{conf}}(t)$ for instance-level
duplicate suppression, allowing search to
continue in target-relevant regions with remaining
exploration opportunities.

The regional exploration opportunity is characterized
by $n_i^a(t)=|\mathcal F_{i,\mathrm{valid}}^a(t)|$,
where $\mathcal F_{i,\mathrm{valid}}^a(t)$ denotes
the set of locally reachable frontiers in $R_i$.
Unevaluated regions are assigned $n_i^a(t)=-1$
to distinguish them from regions without valid
frontiers.

Despite shared spatial indices, TSR states may differ
across robots owing to asynchronous observations
and intermittent communication. The common
representation supports regional information
integration without requiring state synchronization.

\subsection{Persistent Regional Belief Inference}
\label{sec:regional-belief}
While regional exploration opportunities characterize
the availability of further search, prioritizing TSRs
also requires an assessment of target presence.
Let $X_i\in\{0,1\}$ indicate whether TSR $R_i$
contains at least one instance of the queried
category $c^\star$, and let $P_i^a(t)\in[0,1]$
denote robot $a$'s belief in $X_i=1$ at time $t$,
inferred from the persistent regional evidence state
$\boldsymbol{\ell}_i^a(t)$. In persistent
multi-instance search, this regional belief guides the
prioritization of remaining search opportunities as individual
target instances are progressively confirmed.

Search evidence differs not only in its implications
for target presence but also in its temporal evolution.
Scene semantics provide contextual knowledge that
should be revised as the regional scene estimate
evolves. Far-field visual cues provide prospective
support before reliable spatial localization and
should remain informative until the associated
regions are investigated. In contrast, unsuccessful
searches provide increasingly informative negative
evidence as regional search exposure accumulates.
Representing these information sources by a single
belief value would obscure their distinct temporal
properties and make subsequent evidence integration
across robots difficult. We therefore maintain
separate evidence components within a unified
regional belief formulation.

To accommodate observational evidence represented
by measures of regional cue support and search
exposure rather than explicit likelihoods,
we formulate regional belief inference within
the generalized Bayesian framework
of~\cite{bissiri2016general}.
Let $\pi_i^a(t)$ denote the scene-conditioned
reference prior and $\mathcal L_i^a(X,t)$ denote
the loss associated with accumulated observation
evidence.
The regional belief is obtained by minimizing
the expected evidence loss regularized by
the divergence from the reference prior:
\begin{equation}
\label{eq:generalized-belief-inference}
\begin{aligned}
P_i^a(t)=\arg\min_{p\in[0,1]}\quad
&D_{\mathrm{KL}}\!\left(
\operatorname{Ber}(p)
\middle\|
\operatorname{Ber}(\pi_i^a(t))
\right)\\
&+\mathbb E_{X\sim\operatorname{Ber}(p)}
\!\left[\mathcal L_i^a(X,t)\right],
\end{aligned}
\end{equation}
where $\operatorname{Ber}(p)$ denotes a Bernoulli
distribution with parameter $p$, and
$D_{\mathrm{KL}}$ denotes the Kullback--Leibler
divergence.

To account for the opposing effects of far-field
evidence and unsuccessful searches on regional
target beliefs, the evidence loss is defined as
\begin{equation}
\label{eq:regional-observation-loss}
\mathcal L_i^a(X,t)
=
\ell_{i,\mathrm{far}}^a(t)(1-X)
-
\ell_{i,\mathrm{neg}}^a(t)X,
\end{equation}
where $\ell_{i,\mathrm{far}}^a(t)\geq 0$ and
$\ell_{i,\mathrm{neg}}^a(t)\leq 0$ are the
corresponding components of the regional evidence
state in Eq.~\eqref{eq:tsr-evidence-state}.
Far-field evidence penalizes the hypothesis of
target absence, whereas unsuccessful search
penalizes the hypothesis of target presence.

The construction of the reference prior and
the two evidence contributions, followed by
the derivation of the recursive belief update,
is detailed below.

\subsubsection{Scene Conditioned Semantic Prior}

Scene labels and confidence scores obtained from
a vision-language model~\cite{li2022blip} are
accumulated in the local semantic map. Given a
predefined scene category set $\mathcal S$, the
dominant scene category of TSR $R_i$ is estimated
through confidence-weighted voting:
\begin{equation}
\label{eq:regional-scene-voting}
s_i^a(t)
=
\arg\max_{s\in\mathcal S}
\sum_{g\in\mathcal G_{i,\mathrm{obs}}^a(t)}
w_g^a(t)\,
\mathbb I\!\left[\hat s_g^a(t)=s\right],
\end{equation}
where $\mathcal G_{i,\mathrm{obs}}^a(t)$ denotes
the set of cells with valid scene observations
within $R_i$, and $\hat s_g^a(t)$ and $w_g^a(t)$
denote the accumulated scene label and its
associated confidence, respectively.

To relate regional scene semantics to the target
query, a large language model (LLM) is employed
to evaluate commonsense associations between
the queried target category $c^\star$ and a
semantic category $z$, yielding a relevance
score $f_{\mathrm{sem}}(c^\star,z)\in[0,1]$,
where $z$ may represent a scene or object category.
To increase the separation between strongly and
weakly associated scenes, the scene relevance
scores are mapped to the logit domain as
$h_{c^\star}(s)=\operatorname{logit}(
\operatorname{clip}(f_{\mathrm{sem}}(c^\star,s),
\epsilon,1-\epsilon))$,
where clipping with $\epsilon=10^{-3}$ ensures
finite transformed scores.

The scene conditioned reference prior is
constructed by centering the transformed
relevance scores across scene categories:
\begin{equation}
\label{eq:relative-semantic-prior}
\begin{aligned}
\ell_{i,\mathrm{ctx}}^a(t)
&=\operatorname{logit}\!\left(\pi_i^a(t)\right)\\
&=h_{c^\star}(s_i^a(t))-\bar h_{c^\star},\\
\bar h_{c^\star}
&=\frac{1}{|\mathcal S|}
\sum_{s\in\mathcal S}h_{c^\star}(s).
\end{aligned}
\end{equation}
Here, $\bar h_{c^\star}$ establishes a query-specific
reference level across scene categories.
Scenes with above- and below-baseline relevance
provide positive and negative contextual support,
respectively.
For regions without valid scene observations,
$\ell_{i,\mathrm{ctx}}^a(t)=0$, corresponding
to a neutral reference prior.
As the regional scene estimate evolves, the
reference prior is revised rather than repeatedly
reinforced by successive scene observations.

\subsubsection{Prospective Far-Field Evidence}

\begin{figure}[!t]
\centering
\includegraphics[width=0.7\linewidth]{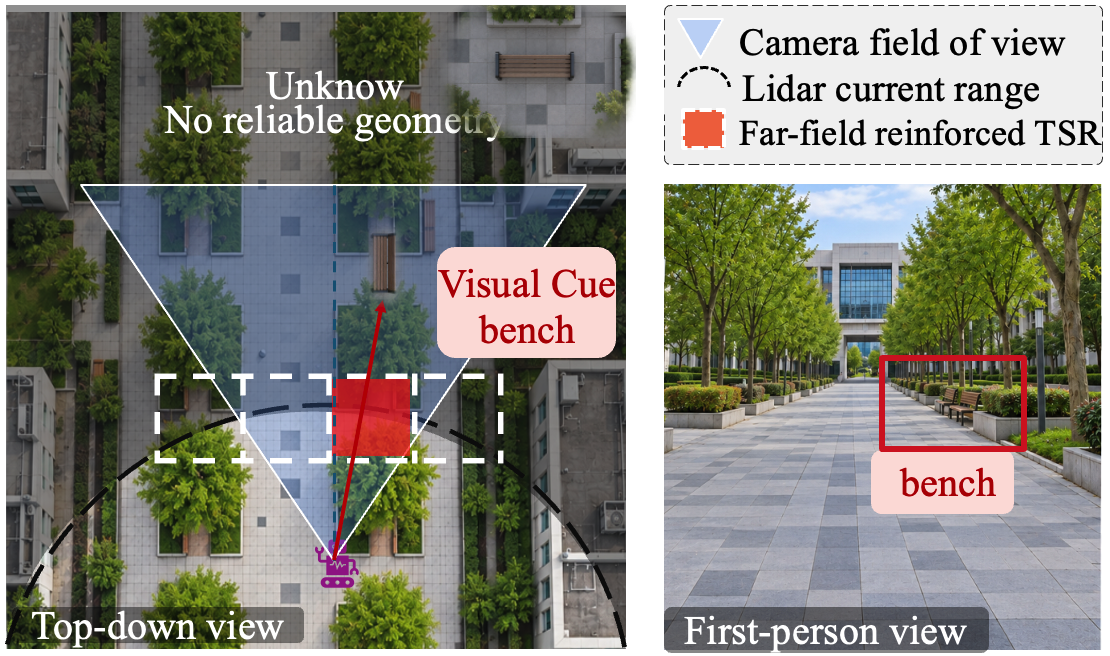}
\caption{Association of far-field visual cues with
boundary TSRs. Directional consistency with frontier
clusters provides prospective regional evidence before
the observed objects can be reliably localized.}
\label{fig:far_field_cue}
\end{figure}

The effective range of visual perception may extend
beyond that of reliable geometric mapping, allowing
target-related objects to be observed before their
metric locations can be determined.
To incorporate such spatially unresolved observations
into regional belief inference, far-field visual cues
are associated with boundary TSRs through directional
consistency with frontier clusters, as illustrated
in Fig.~\ref{fig:far_field_cue}.

Let $o_k^a(t)$, $s_k^a(t)\in[0,1]$, and
$\phi_k^a(t)$ denote the object category, detection
confidence, and bearing in the map frame of the
$k$th far-field cue observed by robot $a$ at time $t$,
respectively.
Confirmed target instances are excluded from
prospective cue generation.
Let $\bar{\mathbf f}_m^a(t)$ denote the centroid of
frontier cluster $m$ within the camera field of view,
and $\mathbf p_a(t)$ denote the robot position.
Given a nonempty set of such clusters, the minimum
angular discrepancy for cue $k$ is computed as
\begin{equation}
\label{eq:farfield-tsr-association}
\delta_k^a(t)=
\min_m
\left|
\operatorname{wrap}\!\left(
\phi_k^a(t)-
\angle(\bar{\mathbf f}_m^a(t)-\mathbf p_a(t))
\right)
\right|,
\end{equation}
where $\operatorname{wrap}(\cdot)$ maps angles
to $[-\pi,\pi)$ and $\angle(\cdot)$ returns the
planar bearing of a vector.
The cue is associated with the TSR $R_{i_k^\star}$
containing the centroid of the minimizing frontier
cluster, provided that
$\delta_k^a(t)\leq\theta_{\max}$, where
$\theta_{\max}$ specifies the maximum allowable
angular discrepancy.
Cues without an admissible association contribute
no regional evidence.
The associated TSR provides a spatial hypothesis
for further investigation of the cue, rather than
an estimate of the object's metric location.
This enables spatially unresolved visual observations
to inform regional search without explicit target
localization.

The instantaneous far-field support for TSR $R_i$
is quantified by combining detection confidence,
semantic relevance, and directional consistency:
\begin{equation}
\label{eq:farfield-region-evidence}
\begin{aligned}
e_{i,\mathrm{far}}^a(t)
=\max_{k:\,i_k^\star=i}\bigl\{
&s_k^a(t)\,
f_{\mathrm{sem}}(c^\star,o_k^a(t))\\
&\cdot[\cos\delta_k^a(t)]_+
\bigr\},
\end{aligned}
\end{equation}
where $[x]_+=\max\{0,x\}$ and
$e_{i,\mathrm{far}}^a(t)=0$ if no cue is associated
with $R_i$.
The maximum operator retains the strongest regional
support without additively accumulating potentially
correlated observations.

During search, visual cues may leave the robot's
field of view before the associated regions are
investigated.
To preserve previously acquired support, the far-field
evidence is recursively updated as
\begin{equation}
\label{eq:persistent-farfield-evidence}
\ell_{i,\mathrm{far}}^a(t)
=
\max\left\{
\ell_{i,\mathrm{far}}^a(t^-),
\beta_{\mathrm{far}}e_{i,\mathrm{far}}^a(t)
\right\},
\end{equation}
where $t^-$ denotes the preceding update and
$\beta_{\mathrm{far}}>0$ scales the far-field
support in the log-odds domain.
Initialized at zero, $\ell_{i,\mathrm{far}}^a(t)$
retains the strongest historical support within
$[0,\beta_{\mathrm{far}}]$, whose influence can be
counterbalanced by subsequent negative evidence.

\subsubsection{Negative Search Evidence}

As regional search progresses, the continued absence of 
target detections provides increasingly informative 
evidence against target presence.
Let $\mathcal G_i$ denote the set of grid cells within 
TSR $R_i$, and $\mathcal G_{i,\mathrm{exp}}^a(t)$ 
denote the subset of cells geometrically observed by 
robot $a$ up to time $t$. 
The accumulated search exposure is defined as
\begin{equation}
\label{eq:search-exposure}
\rho_{i,\mathrm{exp}}^a(t)
=
\frac{
|\mathcal G_{i,\mathrm{exp}}^a(t)|
}{
|\mathcal G_i|
}.
\end{equation}

Geometric coverage is used here as a proxy for
regional search exposure. To avoid premature attenuation of regional target 
beliefs based on limited observations, the effective 
search exposure is defined as
\begin{equation}
\label{eq:effective-search-exposure}
q_i^a(t)
=
\left[
\frac{
\rho_{i,\mathrm{exp}}^a(t)-\tau_{\mathrm{exp}}
}{
1-\tau_{\mathrm{exp}}
}
\right]_+,
\end{equation}
where $\tau_{\mathrm{exp}}\in[0,1)$ specifies the 
exposure threshold beyond which negative evidence 
begins to accumulate.

For TSRs without confirmed targets, the negative 
evidence contribution is given by
\begin{equation}
\label{eq:negative-evidence-logodds}
\ell_{i,\mathrm{neg}}^a(t)
=
-\beta_{\mathrm{neg}}q_i^a(t),
\end{equation}
where $\beta_{\mathrm{neg}}>0$ scales the negative 
evidence in the log-odds domain, bounding its 
contribution within $[-\beta_{\mathrm{neg}},0]$.

As unsuccessful search coverage increases, the 
accumulated negative evidence progressively counteracts 
the support established by scene context and far-field 
observations, allowing previously promising regions 
to be deprioritized even when exploration opportunities 
remain. Upon target confirmation, the accumulated negative
evidence is retained without further accumulation.

\subsubsection{Recursive Belief Revision}

The objective in Eq.~\eqref{eq:generalized-belief-inference}
is strictly convex in $p$ over $(0,1)$. 
The first-order optimality condition, together with
Eqs.~\eqref{eq:regional-observation-loss}
and \eqref{eq:relative-semantic-prior},
yields the unique solution
\begin{equation}
\label{eq:recursive-regional-belief}
\begin{aligned}
L_i^a(t)
&=\operatorname{logit}\!\left(P_i^a(t)\right)\\
&=\operatorname{logit}\!\left(\pi_i^a(t)\right)
+\mathcal L_i^a(0,t)-\mathcal L_i^a(1,t)\\
&=\ell_{i,\mathrm{ctx}}^a(t)
+\ell_{i,\mathrm{far}}^a(t)
+\ell_{i,\mathrm{neg}}^a(t),\\
P_i^a(t)
&=\sigma\!\left(L_i^a(t)\right),
\end{aligned}
\end{equation}
where $\sigma(\cdot)$ denotes the logistic function. 
The resulting belief reflects the combined support of
contextual and observational evidence for target presence
and informs subsequent regional search prioritization.

Belief revision operates on changes in the persistent
evidence state rather than on individual observations.
Let $\Delta\ell_{i,r}^a(t)=
\ell_{i,r}^a(t)-\ell_{i,r}^a(t^-)$ denote the
increment of component $r$.
Using Eq.~\eqref{eq:persistent-farfield-evidence},
the recursive update is expressed as
\begin{equation}
\label{eq:recursive-belief}
\begin{aligned}
L_i^a(t)
={}&L_i^a(t^-)
+\Delta\ell_{i,\mathrm{ctx}}^a(t)\\
&+\left[
\beta_{\mathrm{far}}e_{i,\mathrm{far}}^a(t)
-\ell_{i,\mathrm{far}}^a(t^-)
\right]_+\\
&+\Delta\ell_{i,\mathrm{neg}}^a(t).
\end{aligned}
\end{equation}
For regions without confirmed targets,
$\Delta\ell_{i,\mathrm{neg}}^a(t)
=-\beta_{\mathrm{neg}}
[q_i^a(t)-q_i^a(t^-)]$;
otherwise, $\Delta\ell_{i,\mathrm{neg}}^a(t)=0$.

The reference prior is thus revised as regional
scene estimates evolve, historical far-field support
is retained without repeated reinforcement from cues
of equal or lower strength, and negative evidence
strengthens with increasing unsuccessful search exposure.
Maintaining these components separately preserves
distinctions among evidence sources and their evolution.
This component-wise representation provides the basis
for subsequent asynchronous evidence integration
across robots.

\subsection{Communication Conditioned TSR State Integration}
\label{sec:tsr-state-fusion}

Under intermittent communication, regional search
beliefs are inferred from spatially distributed and
temporally asynchronous evidence. Direct fusion of
regional beliefs obscures the distinctions between
contextual priors, prospective visual support, and
accumulated negative evidence, while successive
information exchanges may lead to repeated
incorporation of shared observations. To preserve
the underlying structure of regional belief inference,
we maintain source-specific TSR states across
communication interruptions and integrate their
evidence components according to their respective
roles in belief formation.

\subsubsection{Asynchronous TSR State Exchange}
When communication becomes available, robots
exchange source-specific TSR records.
For TSR $R_i$, the record generated by robot $a$
is defined as
\begin{equation}
\label{eq:tsr-message}
\mathbf m_i^a(t)
=
\left(
a,\,
\boldsymbol{\kappa}_i,\,
\boldsymbol{\ell}_i^a(t),\,
n_i^a(t),\,
\mathbf f_i^a(t),\,
\nu_i^a(t)
\right),
\end{equation}
where $\mathbf f_i^a(t)$ denotes a representative
frontier goal and $\nu_i^a(t)$ is a monotonically
increasing update index.
Each robot retains at most one record per
source--TSR pair, replacing it only upon receiving
a record with a higher update index.
Records contain source-local rather than integrated
evidence, and their original source identities and
update indices are preserved during relaying.
Consequently, repeated transmission or relaying of
the same record does not introduce additional
evidence into belief inference.

Robot positions, current assignments, and confirmed
target instances are exchanged alongside TSR records
to support coordination and duplicate suppression.

\subsubsection{Component-Wise TSR State Integration}

Let $\mathcal K_i^a(t)$ denote the set of sources
for which TSR records are available to robot $a$,
including its own record when available.
The superscript $b\rightarrow a$ denotes the
latest information originating from robot $b$
and available to robot $a$ at time $t$.
Unlike instantaneous connectivity,
$\mathcal K_i^a(t)$ reflects the accumulated
communication history.

Following the regional belief formulation in
Section~\ref{sec:regional-belief}, contextual
priors and observation evidence are integrated
separately:
\begin{align}
\label{eq:fused-semantic-prior}
\hat{\ell}_{i,\mathrm{ctx}}^a(t)
&=
\frac{
\sum_{b\in\mathcal K_{i,\mathrm{ctx}}^a(t)}
\ell_{i,\mathrm{ctx}}^{b\rightarrow a}(t)
}{
|\mathcal K_{i,\mathrm{ctx}}^a(t)|
},
\\
\label{eq:fused-farfield-evidence}
\hat{\ell}_{i,\mathrm{far}}^a(t)
&=
\max_{b\in\mathcal K_i^a(t)}
\ell_{i,\mathrm{far}}^{b\rightarrow a}(t),
\\
\label{eq:neg_evidence}
\hat{\ell}_{i,\mathrm{neg}}^a(t)
&=
\min_{b\in\mathcal K_i^a(t)}
\ell_{i,\mathrm{neg}}^{b\rightarrow a}(t),
\end{align}
where $\mathcal K_{i,\mathrm{ctx}}^a(t)
\subseteq\mathcal K_i^a(t)$ contains only sources
providing valid contextual estimates.
When this set is empty,
$\hat{\ell}_{i,\mathrm{ctx}}^a(t)=0$.

The integration operators are selected according
to the semantics of individual evidence components.
Averaging contextual log-odds yields an equal-weight
logarithmic pool of the source priors, minimizing
the average KL divergence from the integrated
prior to the source priors.
The maximum operator extends far-field evidence
persistence across robots without additively
reinforcing potentially correlated visual cues.
For regions without confirmed targets, the minimum
negative contribution corresponds to the maximum
source-wise search exposure, yielding a conservative
lower bound on the effective exposure of their
combined observed areas without exchanging
cell-level coverage information.

The communication-conditioned regional belief
is subsequently obtained as
\begin{equation}
\label{eq:fused-tsr-belief}
\hat P_i^a(t)
=
\sigma\!\left(
\hat{\ell}_{i,\mathrm{ctx}}^a(t)
+
\hat{\ell}_{i,\mathrm{far}}^a(t)
+
\hat{\ell}_{i,\mathrm{neg}}^a(t)
\right).
\end{equation}
The integrated belief depends only on the latest retained
record from each source, regardless of the order or number
of message receptions. In the absence of external records, this
formulation reduces to the local belief in
Eq.~\eqref{eq:recursive-regional-belief}.

Unlike persistent target evidence, exploration
opportunities depend on the evolving frontier
configuration and robot-specific accessibility.
To discourage redundant
exploration, regional eligibility is determined using
a conservative rule:
\begin{equation}
\label{eq:fused-exploration-opportunity}
\hat n_i^a(t)
=
\min_{\substack{
b\in\mathcal K_i^a(t)\\
n_i^{b\rightarrow a}(t)\geq 0
}}
n_i^{b\rightarrow a}(t),
\end{equation}
with $\hat n_i^a(t)=-1$ when no valid frontier
assessment is available. A TSR is excluded from further assignment
if any available source reports zero valid frontiers. 

Local belief revision and inter-robot evidence
integration thus operate on the same persistent
evidence representation. Rather than introducing
a separate fusion rule at the belief level,
the integrated evidence state is used to reconstruct
regional beliefs through the same inference
formulation employed for local observations.
This allows regional search priorities to evolve
with both locally acquired and asynchronously
received evidence, without requiring synchronized
belief states across the team.

\subsection{Distributed Belief-Aware TSR Assignment}
\label{sec:complementary-search}
The integrated TSR states characterize where further search
is possible and where the queried target is likely to be
present. Distributing search effort among robots, however,
requires additional consideration of robot-dependent access
costs and teammate assignments.
Under intermittent communication, currently connected
robots can be considered jointly for complementary task
allocation, whereas disconnected teammates are accounted
for using their previously exchanged coordination
information.
Accordingly, each robot constructs a local assignment
problem that jointly considers regional target beliefs,
access costs, and retained teammate commitments.

\subsubsection{Belief-Guided TSR Evaluation}
\label{sec:robot_tsr_assignment_cost}

Candidate TSRs are first identified according to their
remaining exploration opportunities.
Let $\mathcal H_{i,\mathrm{valid}}^a(t)$ denote the set
of valid frontier goals associated with TSR $R_i$
available to robot $a$, including locally maintained
and received representative frontier goals.
The candidate TSR set is defined as
\begin{equation}
\label{eq:candidate-tsr-set}
\mathcal R^a(t)
=
\left\{
R_i\in\mathcal R
\;\middle|\;
\hat n_i^a(t)>0,\;
\mathcal H_{i,\mathrm{valid}}^a(t)\neq\emptyset
\right\}.
\end{equation}
The geometric state thus determines the availability of
further search opportunities, whereas the integrated regional
belief provides a target-conditioned priority for investigating
these opportunities.

The utility of searching a candidate TSR also depends
on the effort required by the assigned robot to reach it.
Let $\mathcal A^a(t)$ denote the set comprising robot
$a$ and its currently connected teammates.
For robot $j\in\mathcal A^a(t)$, the access cost to
$R_i\in\mathcal R^a(t)$ is estimated as
\begin{equation}
\label{eq:access_cost}
d_{ji}^a(t)
=
\min_{\mathbf f\in\mathcal H_{i,\mathrm{valid}}^a(t)}
\tilde d_{\mathrm{path}}^a
\left(
\hat{\mathbf p}_j^a(t),\mathbf f
\right),
\end{equation}
where $\hat{\mathbf p}_j^a(t)$ denotes the latest
available position of robot $j$, and
$\tilde d_{\mathrm{path}}^a$ estimates the travel
distance using the geometric information available
to robot $a$.
Euclidean distance is used when the available map
information is insufficient for path-length estimation.
The minimizing frontier is retained as the corresponding
navigation goal $\mathbf g_{ji}^a(t)$.

The estimated travel distances are normalized by the
maximum distance in the local robot--TSR access-cost
matrix, yielding $\bar{d}_{ji}^{a}(t)\in[0,1]$.
The search utility of assigning robot $j$ to TSR $R_i$
is then defined as
\begin{equation}
\label{eq:belief-guided-utility}
U_{ji}^{a}(t)=\lambda_p\hat{P}_i^a(t)
-\lambda_d\bar{d}_{ji}^{a}(t),
\end{equation}
where $\lambda_p,\lambda_d>0$ balance the regional target
belief and the normalized access cost.

Through the integrated belief $\hat P_i^a(t)$,
the search utility evolves with accumulated target
evidence even when the geometric exploration state
remains unchanged.

\subsubsection{Commitment-Aware Distributed Assignment}
\label{sec:decentralized_tsr_assignment}

Independent utility maximization may lead multiple
robots to select the same TSR.
For currently connected teammates, such redundancy
can be reduced through joint one-to-one assignment.
Disconnected teammates, however, may continue
executing their previously assigned tasks and cannot
be directly included in the current joint assignment.
Their latest reported TSR assignments are therefore
retained as soft commitments to account for potential
redundancy across disconnected robots.

Let $\hat y_k^a(t)$ denote the latest TSR assignment
of teammate $k$ available to robot $a$, with
$\hat y_k^a(t)=\varnothing$ indicating that no
commitment is available.
For each candidate TSR, a commitment indicator is
defined as
\begin{equation}
\label{eq:tsr_commitment_suppression}
S_i^a(t)
=
\max_{\substack{
k\notin\mathcal A^a(t)\\
\hat y_k^a(t)\neq\varnothing
}}
\mathbb I\!\left[
\hat y_k^a(t)=R_i
\right],
\end{equation}
where the maximum over an empty set is defined as
zero.
A nonzero indicator identifies a region that was last
assigned to at least one currently disconnected
teammate.
Stored commitments are revised when updated assignment
information is received.

The robot--TSR assignment cost is constructed as
\begin{equation}
\label{eq:robot_tsr_cost}
C_{ji}^a(t)
=
-U_{ji}^a(t)
+
\lambda_s S_i^a(t),
\end{equation}
where $\lambda_s>0$ controls the penalty associated
with potential task redundancy.

Since a retained commitment may no longer reflect the
current assignment of a disconnected teammate, it is
introduced as a soft penalty rather than a hard exclusion
constraint.
This discourages redundant assignments while retaining
the possibility of reassigning a previously committed
region.
Moreover, teammate commitments affect only the allocation
cost and do not alter the underlying target-presence
belief, preserving the distinction between regional
search value and potential coordination redundancy.

Based on the resulting costs, each robot independently
solves a linear assignment problem over its currently
connected team $\mathcal A^a(t)$ and candidate TSR set
$\mathcal R^a(t)$.
Let $x_{ji}^a(t)\in\{0,1\}$ indicate whether robot $j$
is assigned to TSR $R_i$ in the local assignment
computed by robot $a$.
The optimization problem is formulated as
\begin{equation}
\label{eq:local_assignment}
\begin{aligned}
\mathbf X^{a*}(t)
=\arg\min_{\mathbf X^a}\quad&
\sum_{j,i} C_{ji}^a(t)x_{ji}^a(t)\\
\mathrm{s.t.}\quad&
\sum_i x_{ji}^a(t)\leq 1,
\quad \forall j,\\
&
\sum_j x_{ji}^a(t)\leq 1,
\quad \forall i,\\
&
\sum_{j,i}x_{ji}^a(t)=K^a(t),\\
&
x_{ji}^a(t)\in\{0,1\},
\end{aligned}
\end{equation}
where $j\in\mathcal A^a(t)$,
$R_i\in\mathcal R^a(t)$, and
$K^a(t)=\min\{|\mathcal A^a(t)|,
|\mathcal R^a(t)|\}$.
The constraints enforce one-to-one matching
within the local assignment while maximizing
the number of assigned robots.

The resulting linear assignment problem is solved
using the Hungarian algorithm~\cite{kuhn1955hungarian}.
Each robot executes its own assignment from the locally computed solution.
Task assignments are continuously revised in response to evolving regional beliefs, communication connectivity, and teammate commitments, enabling adaptive division of search effort throughout the mission. Although assignment problems are solved independently, each local optimization explicitly accounts for task competition among currently connected robots. Together with retained commitments from disconnected teammates, this formulation mitigates redundant task selections without requiring identical assignment solutions across the team.

\subsection{Online TSR Search Execution}
Robot $a$ assigned to TSR $R_i$ navigates toward the
corresponding frontier goal $\mathbf g_{ai}^a(t)$
using A*~\cite{hart1968formal} for global path planning on an
occupancy grid
and the Timed Elastic Band (TEB)
planner~\cite{rosmann2012trajectory} for local trajectory
optimization. For goals beyond the currently mapped
free space, the robot advances via reachable intermediate
frontiers as the map expands.
Potential target detections are localized through
visual--LiDAR association and approached for close-range
confirmation. Confirmed instances are recorded in
$\mathcal T_a^{\mathrm{conf}}(t)$ for duplicate suppression and shared
with teammates when communication permits.
Throughout execution, newly acquired observations and
asynchronously received information are incorporated
into the persistent TSR states and local team view,
driving subsequent belief revision and task reassignment.

\begin{figure*}[!t]
\centering
\includegraphics[width=1.97\columnwidth]{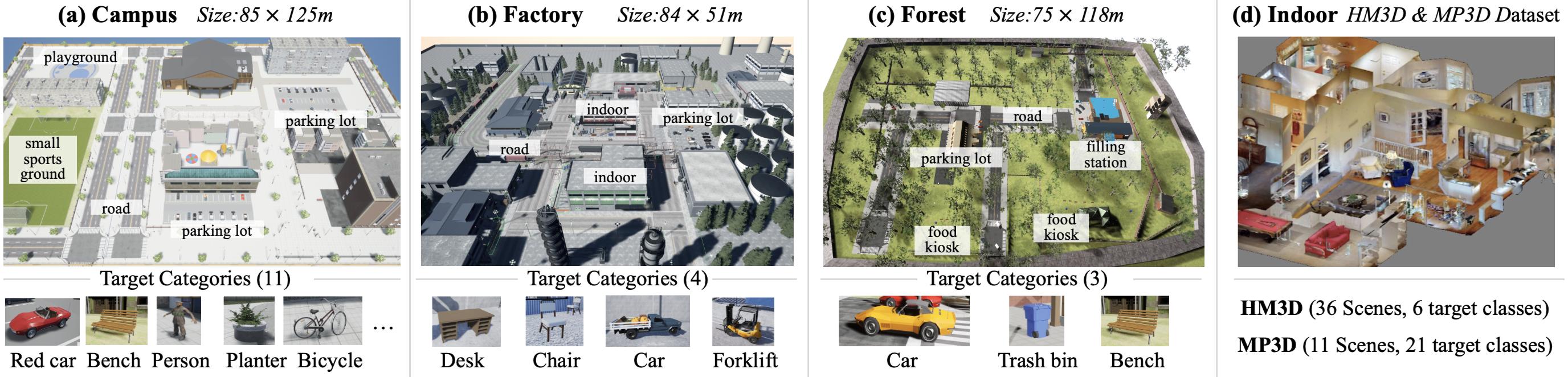}
\caption{Simulation environments and representative target objects for multi-robot target search. (a)--(c) Campus, factory, and forest environments constructed in Unreal Engine, encompassing diverse spatial structures and target distributions. (d) Indoor benchmark environments from the HM3D and MP3D datasets.}
\label{fig:simulation_scenes}
\end{figure*}

\begin{figure}[!t]
\centering
\captionsetup{font=normalsize,labelfont=normalfont,textfont=normalfont}
\captionsetup[subfloat]{font=normalsize,labelfont=normalfont,textfont=normalfont}
\subfloat[Robot configuration]{%
\includegraphics[width=0.48\linewidth,height=0.30\linewidth]{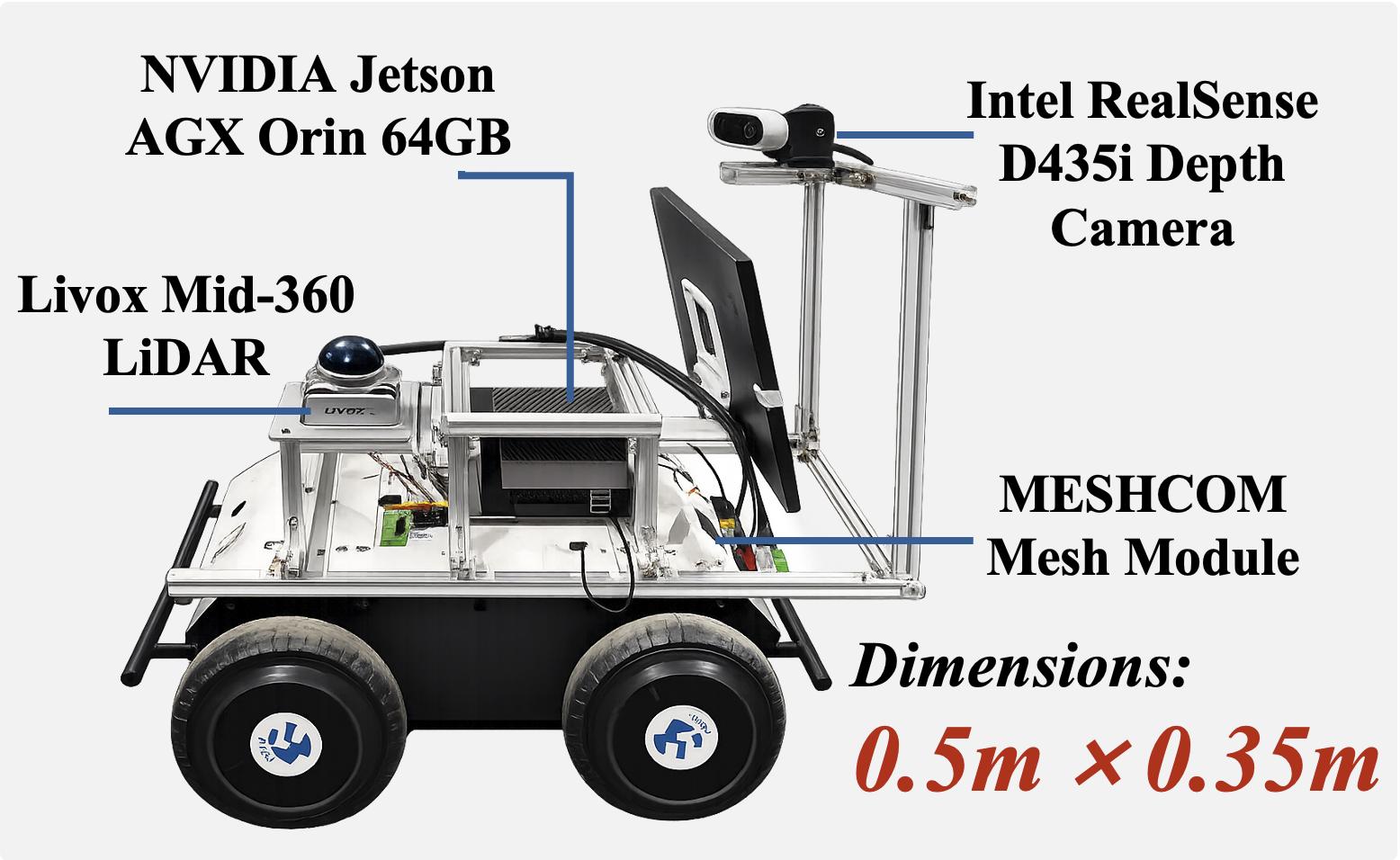}}
\hfil
\subfloat[Robot team]{%
\includegraphics[width=0.45\linewidth,height=0.30\linewidth]{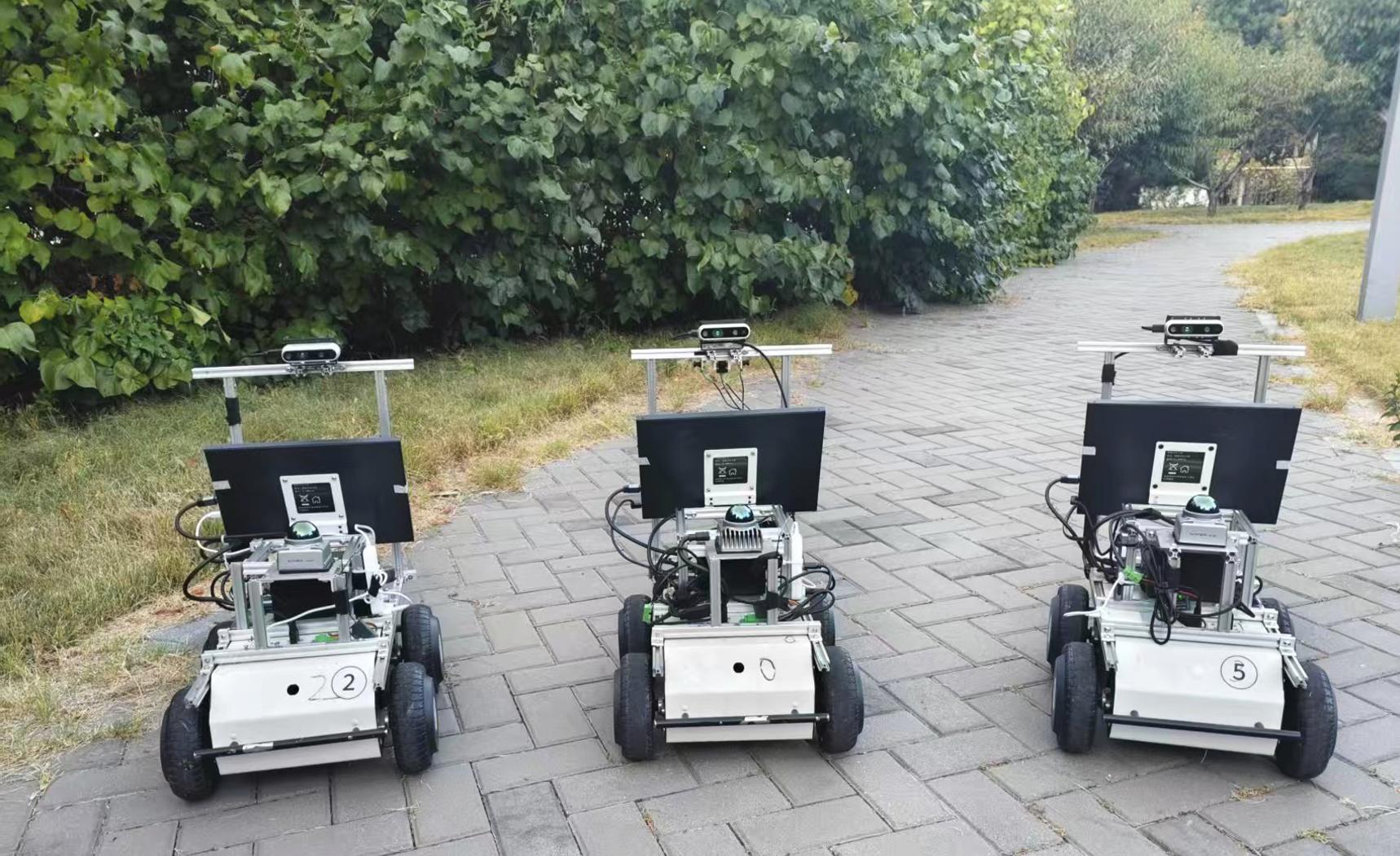}}
\vspace{-2pt}
\caption{Robotic platforms used in the real-world experiments.
(a) Individual robot equipped with onboard computation,
LiDAR, an RGB-D camera, and a wireless mesh communication
module. (b) Three-robot team.}
\label{fig:robot_platform}
\end{figure}

\section{Experiments}
\label{sec:Implementation}
The experiments investigate the ability of CoSeek to sustain
target-directed search and spatially complementary coordination
without continuous inter-robot communication. The experimental protocols are summarized
in Table~\ref{tab:eval_overview}.

\begin{table}[t]
    \centering
    \caption{Summary of experimental protocols.}
    \label{tab:eval_overview}
    \footnotesize
    \setlength{\tabcolsep}{2pt}
    \renewcommand{\arraystretch}{1.12}
    \begin{tabular*}{\columnwidth}{@{}l@{\hspace{5pt}}l@{\extracolsep{\fill}\hspace{4pt}}ccc@{}}
        \toprule
        \textbf{Evaluation} & \textbf{Environment} & $\boldsymbol{N}$ & \textbf{Budget} & \textbf{Comm.} \\
        \midrule

        \rowcolor{evalgroup}[0pt][0pt]
        \multicolumn{5}{@{}l}{\hspace{2pt}\textit{V-B. Search and coordination}} \\
        Persistent search & UE & 3 & 500 m & 20 m \\
        Comm. range & Campus & 3 & 500 m & NC--Full \\
        Team scalability & Campus & 2--9 & 250 m$^{*}$ & 20 m \\
        Dynamic membership & Factory & $2{\to}3{\to}2$ & -- & 20 m \\

        \addlinespace[2pt]
        \rowcolor{evalgroup}[0pt][0pt]
        \multicolumn{5}{@{}l}{\hspace{2pt}\textit{V-C. Comparative evaluation}} \\
        Multi-instance & UE & 3 & 500 m & Full/20 m \\
                       & MP3D & 3 & 300 m & Full/10 m \\
        Single-instance & HM3D/MP3D & 2 & 500 steps$^*$ & Full \\

        \addlinespace[2pt]
        \rowcolor{evalgroup}[0pt][0pt]
        \multicolumn{5}{@{}l}{\hspace{2pt}\textit{V-D. Mechanism analysis and ablation}} \\
        Belief ablation & Campus & 3 & 500 m & 20 m \\
        Belief ranking & Campus & 3 & 500 m & 20 m \\
        Coordination ablation & Campus & 3 & 500 m & 20 m \\

        \addlinespace[2pt]
        \rowcolor{evalgroup}[0pt][0pt]
        \multicolumn{5}{@{}l}{\hspace{2pt}\textit{V-E. Real-world evaluation}} \\
        Field trials & Real sites & 2--3 & -- & 10/30 m \\
        \bottomrule
    \end{tabular*}

    \par\vspace{2pt}
    {\scriptsize\raggedright
    \noindent
    $N$: team size; NC: no communication; Full: unrestricted communication.
    Budgets are team-level unless marked with $^{*}$ (per robot).
    UE comprises the campus, factory, and forest environments.\par}
\end{table}

\subsection{Experimental Setup}
\subsubsection{Environments and Implementation}
\label{sec:simulation_environments}

As shown in Fig.~\ref{fig:simulation_scenes}, three
large-scale environments are constructed in Unreal Engine
(UE) with AirSim~\cite{shah2018airsim}: a campus with diverse functional areas,
a factory with interconnected indoor and outdoor spaces,
and a forest with dense vegetation and spatially dispersed
targets. They contain 11, 4, and 3 target categories,
respectively. Indoor experiments are conducted in Habitat~\cite{savva2019habitat}
using the Matterport3D (MP3D)~\cite{chang2017matterport3d} and
Habitat-Matterport 3D (HM3D)~\cite{ramakrishnan2021hm3d} datasets.
The ObjectNav validation splits cover 11 MP3D scenes with 21 target categories
and 36 HM3D v0.2 scenes with six categories~\cite{shen2025mcoconav}.

In UE, each robot is equipped with a camera with a 90$^\circ$ field of view and a frontal LiDAR with a 110$^\circ$ field of view and a sensing range of 10m. GroundingDINO~\cite{liu2024groundingdino}, MobileSAM~\cite{zhang2023mobilesam}, and BLIP~\cite{li2022blip} are employed for open-vocabulary object detection, instance segmentation, and scene description, respectively. In Habitat, RGB-D observations and simulator provided ground-truth semantic segmentation are used with a 79$^\circ$ horizontal field of view and a maximum sensing range of 5$\mathrm{m}$, allowing search and coordination performance to be examined independently of semantic segmentation errors.

For CoSeek, scene--target and object--target semantic
relevance scores are precomputed using DeepSeek-V3
and cached for online belief updates. TSR sizes are set to 2m$\times$2m in Habitat and 4m$\times$4m in UE. The belief inference parameters are set to
$\theta_{\max}=0.52\,\mathrm{rad}$,
$\beta_{\mathrm{far}}=1.0$,
$\beta_{\mathrm{neg}}=4.0$, and $\tau_{\mathrm{exp}}=0.5$.
The assignment weights
$(\lambda_p,\lambda_d,\lambda_s)$
are set to $(0.75,0.25,0.5)$.
These settings are kept fixed across tasks unless otherwise
specified.
All simulations are run on a workstation with an Intel
Core i9-14900KF CPU, an NVIDIA RTX 4090 GPU, and 32 GB
of RAM. In CoSeek, perception and high-level decision
making operate at 2\,Hz and 1\,Hz, respectively.

\begin{figure*}[t]
\centering
\includegraphics[width=0.95\textwidth]{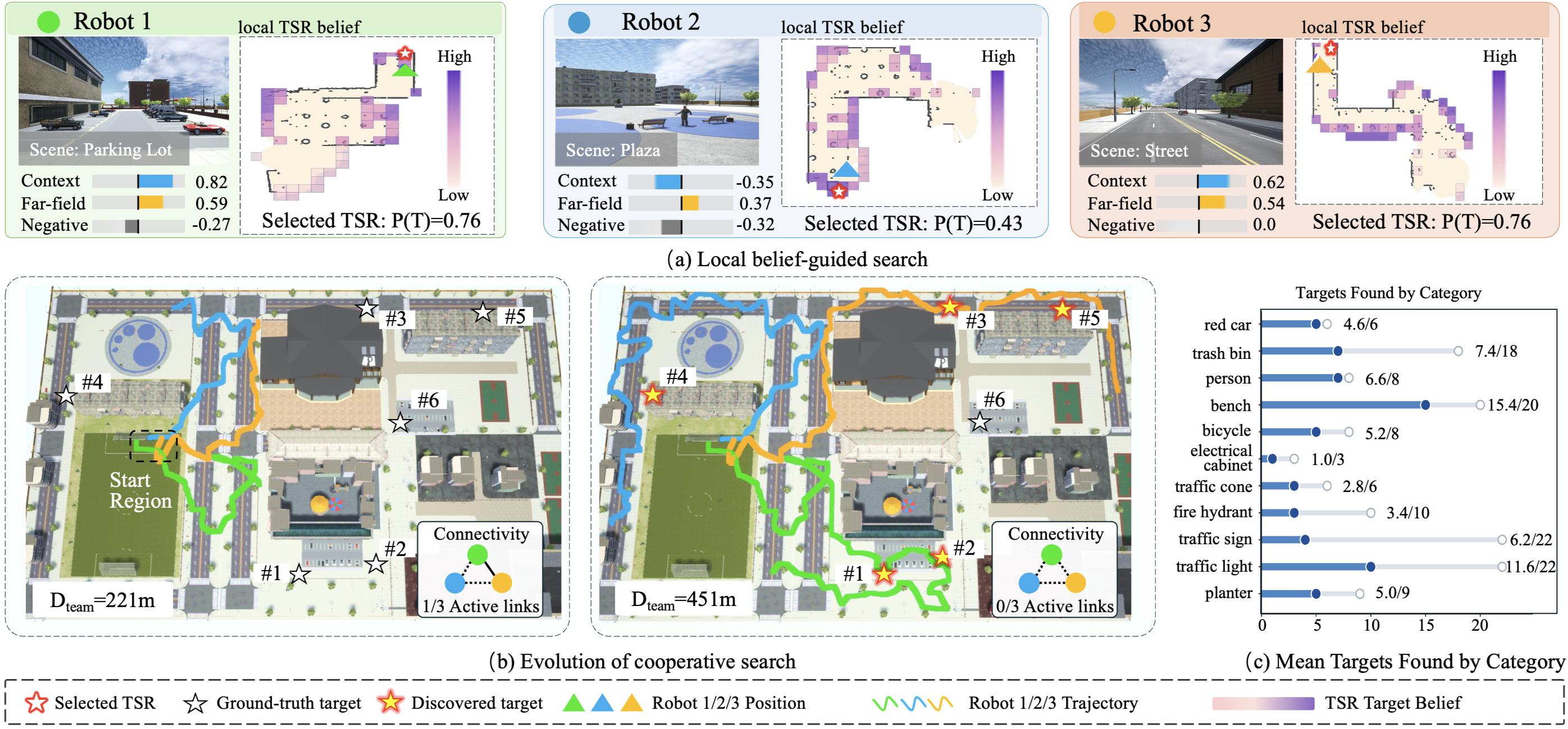}
\caption{Persistent multi-instance target search in the campus
environment. (a) Local observations, regional belief maps, and
selected TSRs during a representative red-car search episode.
(b) Evolution of team trajectories, target discoveries, and
inter-robot connectivity at cumulative team travel distances
of 221 and 451~m. (c) Mean numbers of discovered target instances
and corresponding annotated totals across target categories.}
\label{fig:persistent_process}
\end{figure*}

\subsubsection{Search Tasks and Protocols}
\label{sec:search_protocols}
We primarily consider persistent multi-instance search,
where the objective is to discover as many distinct target
instances as possible within a prescribed budget.
Single-instance search is additionally evaluated on standard
indoor benchmarks, where the team aims to locate any
instance matching the target query.
Neither target locations nor instance counts are known
a priori.

Single-instance search in Habitat follows the protocol
of MCoCoNav~\cite{shen2025mcoconav}, using two robots
with a budget of 500 actions each. Multi-instance search
in MP3D and UE uses three robots with team
travel budgets of 300\,m and 500\,m, respectively.
The success thresholds are 0.2\,m in Habitat and 1\,m
in UE. Each confirmed target instance is counted only
once. In our runs, communication is restricted by pairwise distance,
with nominal ranges of 10\,m in Habitat and 20\,m in UE.

All re-evaluated methods use the same sensing
configuration within each environment. Habitat
single-instance baseline results are taken from
\cite{shen2025mcoconav}. Multi-instance comparisons
are repeated five times with varying initial robot
poses, and results are reported as means and standard
deviations where applicable. All methods are evaluated using the same target queries
and initial robot poses within each run. Each UE multi-instance comparison run comprises
18 target-query episodes with 212 annotated instances.
Each MP3D run comprises 37 target-query episodes
with 780 annotated instances.

\subsubsection{Evaluation Metrics}
\label{sec:evaluation_metrics}

For persistent multi-instance search, we report the total number of distinct target instances discovered across query episodes (Found) and the corresponding recall under the prescribed search budget (Recall):

\begin{equation}
\mathrm{Recall} =
\frac{\sum_{k=1}^{K} N_{\mathrm{found}}^{(k)}(B_k)}
{\sum_{k=1}^{K} N_{\mathrm{gt}}^{(k)}},
\label{eq:recall_budget}
\end{equation}
where $K$ is the number of query episodes, $B_k$ is the budget for episode $k$, and $N_{\mathrm{found}}^{(k)}(B_k)$ and $N_{\mathrm{gt}}^{(k)}$ are the numbers of discovered and ground-truth target instances, respectively. Found and Recall are computed by pooling all query
episodes within each run. Within each run, Time to first target (TTFT), including computational
delays, and cumulative team travel distance to first
discovery (Dist@FT) are averaged over successful episodes, while
Overlap and Data are averaged over all episodes.

For single-instance search in Habitat, we report the
success rate (SR) and success weighted by path length (SPL)~\cite{yu2023conavgpt}. Search redundancy is quantified by the proportion of collectively observed free-space cells independently observed by at least two robots (Overlap), using grid resolutions of 0.05m in Habitat and 0.2m in UE. Communication cost (Data) is reported as the mean volume of data transmitted by the team per episode, counting each transmission once regardless of the number of reachable recipients.

\subsection{Persistent Search and Decentralized Coordination}
\subsubsection{Persistent Multi-Instance Target Search} 

Persistent multi-instance search is evaluated across the three UE environments with a team travel budget of 500~m
and a communication range of 20~m. Fig.~\ref{fig:persistent_process}(a) illustrates how different sources of evidence jointly shape regional search priorities in a representative red-car search episode. While scene context favors parking areas and roads, far-field evidence provides additional support for investigating the plaza TSR despite its less favorable contextual and search evidence.

As shown in Fig.~\ref{fig:persistent_process}(b), the three robots progressively distribute their search effort across different parts of the campus, investigating roads and parking areas from different directions. The resulting spatial dispersion is accompanied by a gradual loss of inter-robot connectivity. Nevertheless, search continues without continuous information exchange, with five of the six red cars discovered by a cumulative team travel distance
of 451~m, when all communication links are lost.

Across the 18 UE target-query tasks, CoSeek discovers an
average of 121.2 of the 212 annotated instances over five
runs, corresponding to an overall recall of 57.17\%.
Fig.~\ref{fig:persistent_process}(c) further reports the discovery results across
individual target categories in the campus environment.
 
\begin{figure*}[!t]
\centering
\includegraphics[width=0.95\textwidth]{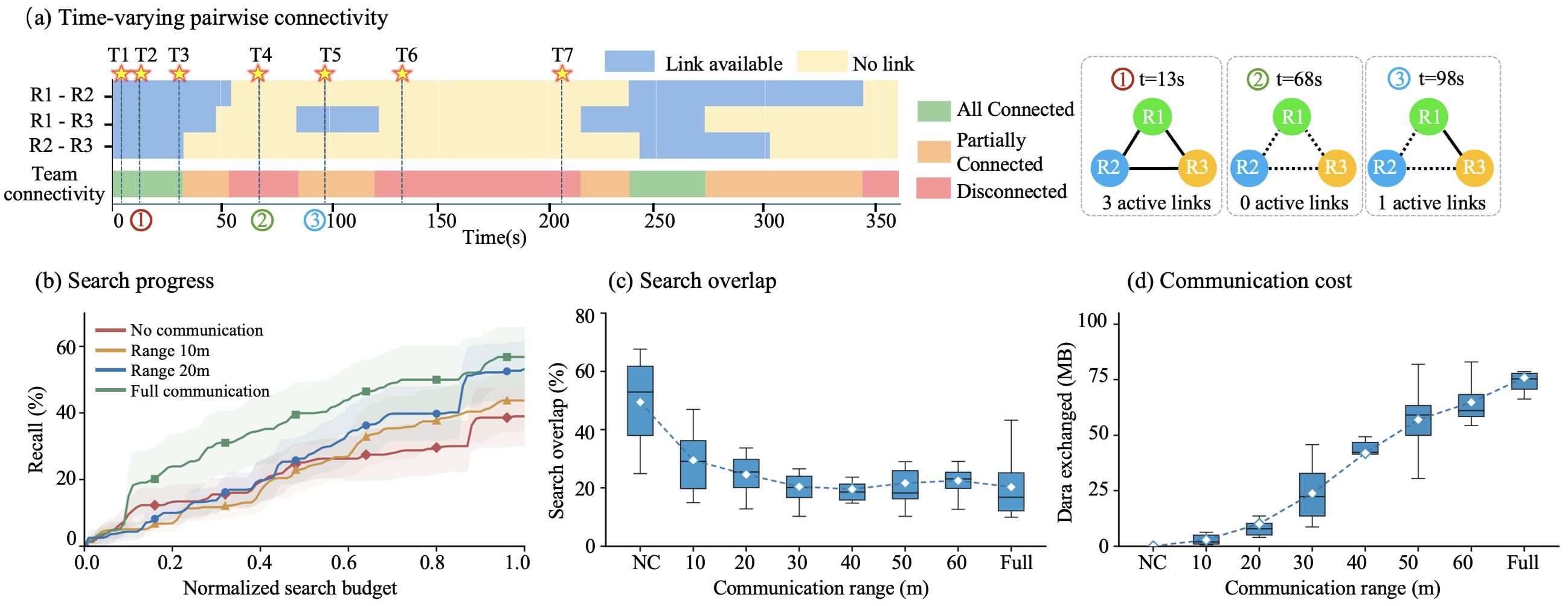}
\caption{Effect of communication range on multi-robot target
search in the campus environment. (a) Time-varying inter-robot
connectivity during a representative person-search episode.
T1--T7 mark successive target discoveries, and the insets
show representative communication topologies.
(b) Recall versus normalized team travel budget.
(c) Search overlap. (d) Transmitted data volume.
NC and Full denote no communication and unrestricted
communication, respectively. Shaded bands indicate standard
deviations; boxes, horizontal lines, and diamonds denote
interquartile ranges, medians, and means, respectively.}
\label{fig:communication_analysis}
\end{figure*}

\begin{figure}[!t]
\centering
\includegraphics[width=0.45\textwidth]{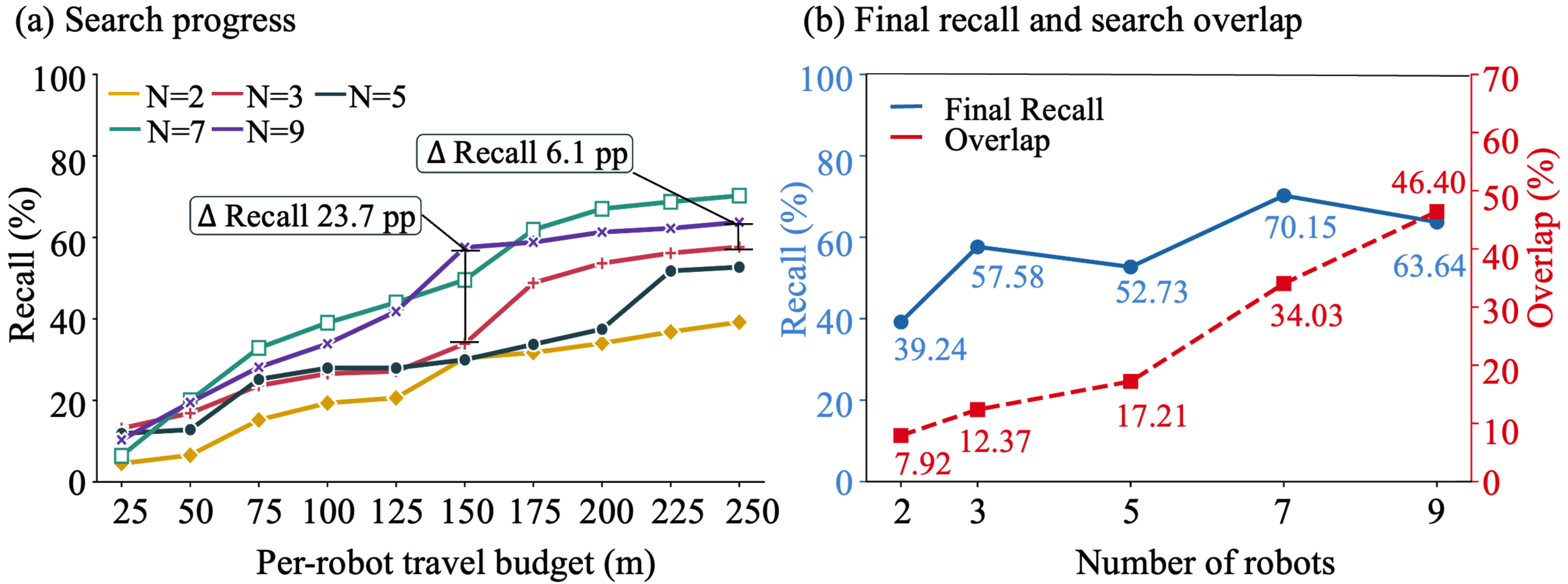}
\caption{Effect of team size on multi-robot target search under a fixed communication range of 20 m. (a) Evolution of target recall with the per-robot travel budget. (b) Final target recall and search overlap at a travel budget of 250 m per robot.}
\label{fig:team_scalability}
\end{figure}

\subsubsection{Coordination under Limited Communication}
The coordination performance of CoSeek is evaluated under varying communication ranges in the campus environment, including no communication and full communication, across 11 target-query tasks with five repeated runs per task. Fig.~\ref{fig:communication_analysis}(a) illustrates the evolution of team connectivity during a representative person-search episode with a communication range of 20m. As robots disperse, pairwise connectivity varies from full to partial to none. Target discovery continues even under complete disconnection, and previously exchanged TSR states remain available for later local decisions and coordination.

Substantial coordination gains are obtained even at short communication ranges. As shown in Fig.~\ref{fig:communication_analysis}(b) and (c), a communication range of 20m nearly halves the search overlap relative to the no-communication setting, from 49.47\% to 24.58\%, while increasing target recall from 38.9\% to 52.4\% within the same travel budget. The concurrent reduction in search redundancy and increase in target recall indicate that intermittent information exchange promotes a more spatially complementary distribution of search effort.

Notably, the reduction in search redundancy is largely achieved at relatively short communication ranges. Further extending the communication range yields marginal improvements in search overlap, whereas the volume of transmitted data continues to increase, as shown in Fig.~\ref{fig:communication_analysis}(c) and (d). With a communication range of 20m, CoSeek achieves approximately 92\% of the recall obtained with full communication while transmitting only 13.2\% as much data. Together with the continued
target discoveries during periods of disconnection in
Fig.~\ref{fig:communication_analysis}(a), these results indicate that substantial
coordination benefits can be retained without continuous
inter-robot connectivity.
 
\begin{figure*}[!t]
\centering
\includegraphics[width=0.95\textwidth]{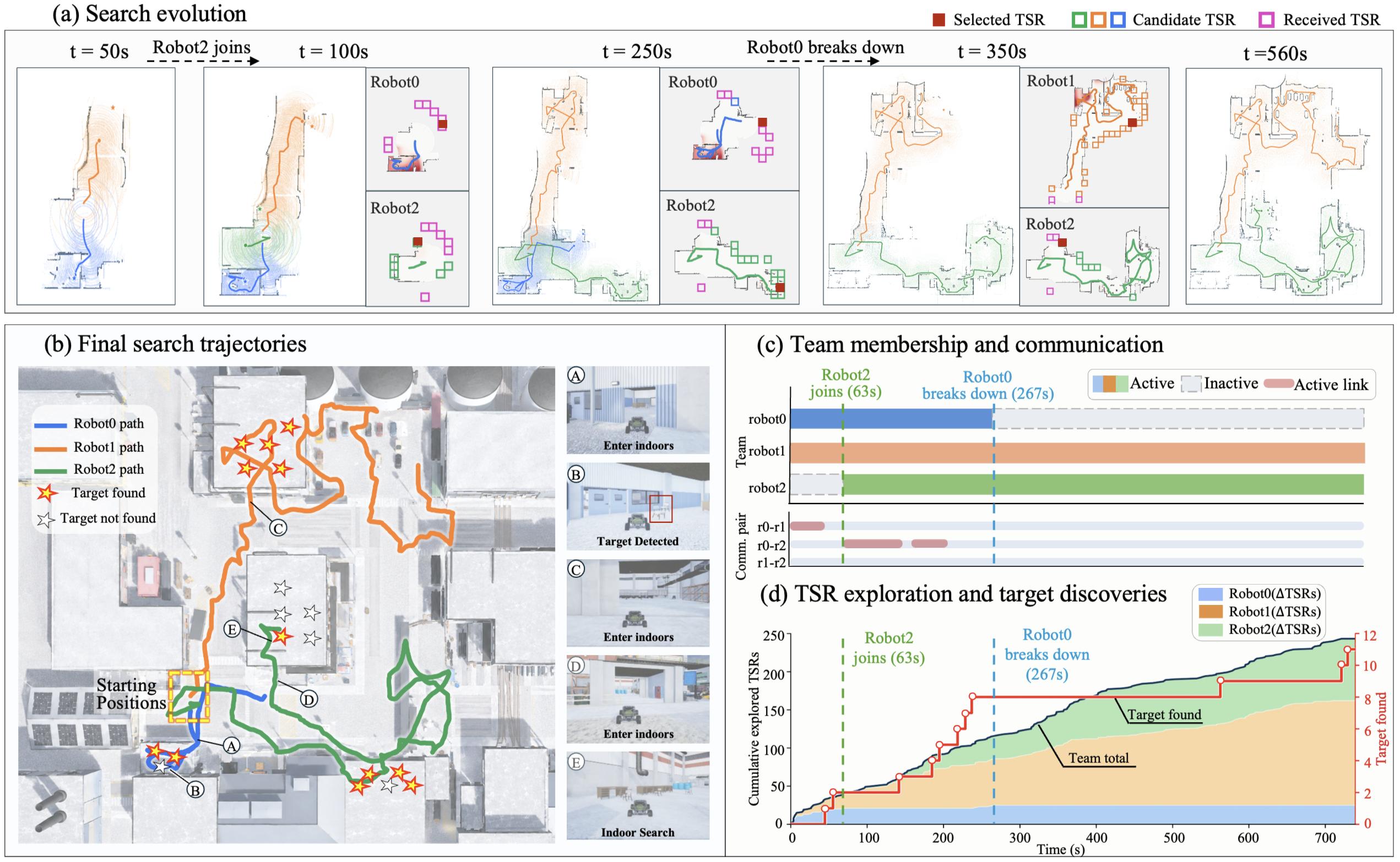}
\caption{Multi-robot target search under dynamic team membership
and a communication range of 20~m in the factory environment. (a) Evolution of the search process at representative timestamps, with local map insets showing candidate, received, and selected TSRs. (b) Final search trajectories and target discovery results, with A–E marking the locations of the corresponding scene views. (c) Team membership and pairwise connectivity. Robot 2 joins
at $t=63$~s, and Robot 0 fails at $t=267$~s. (d) Cumulative TSR exploration and target discoveries. The stacked areas represent individual robots' contributions to newly explored TSRs, the dark curve represents the team total, and the red step curve indicates the cumulative number of discovered target instances.}
\label{fig:dynamic_team}
\end{figure*}

\subsubsection{Team Scalability}
\label{sec:team_scalability}

The scalability of CoSeek is evaluated in the UE campus
environment with teams of 2, 3, 5, 7, and 9 robots under
a fixed communication range of 20\,m and an individual
travel budget of 250\,m per robot. Each of the 11
target-query tasks is repeated five times for each team size.

As shown in Fig.~\ref{fig:team_scalability}(a), the benefits of
increased team capacity are particularly evident during
the intermediate stages of search. With a travel budget
of 150\,m per robot, the nine-robot team nearly matches
the final recall achieved by the three-robot team at
250\,m per robot.

Final recall reaches its highest value of 70.15\% with seven robots,
compared with 39.24\% with two robots, as shown in Fig.~\ref{fig:team_scalability}(b). Further increasing the team size to nine robots reduces recall to 63.64\%
while increasing search overlap from 34.03\% to 46.40\%,
despite the larger aggregate travel budget. As the team size increases within a fixed environment,
maintaining spatial complementarity among a larger
number of robots becomes more challenging, particularly
under intermittent information exchange. The increased
search overlap suggests that the benefits of additional
search capacity depend on both the available search
opportunities and the effectiveness of coordination
under limited communication.

\subsubsection{Adaptation to Dynamic Team Membership}
\label{sec:dynamic_team}

The adaptability of CoSeek to dynamic team membership is examined in a multi-instance search experiment in the factory environment with a communication range of 20m. Robots 0 and 1 initially perform the search. Robot2 joins the team at $t=63s$, and Robot 0 subsequently fails at $t=267s$. As shown in Fig.~\ref{fig:dynamic_team}(a) and (c), Robot0 fails after losing communication with the other robots, and its failure remains unknown to the remaining team members.

Upon joining, Robot2 acquires previously accumulated regional search information through intermittent communication with Robot 0 and incorporates it into its local TSR states. As the regional search decisions evolve in Fig.~\ref{fig:dynamic_team}(a), Robot2 progressively extends its search into a different part of the factory, complementing the ongoing search of Robot1. The accumulated search knowledge is thus utilized by the newly joined robot to contribute to the ongoing team search.

Following the failure of Robot~0, Robots~1 and~2 continue to refine their regional search priorities based on locally maintained TSR states. Their search efforts remain spatially complementary, extending across outdoor passages and into different buildings, as illustrated in Fig.~\ref{fig:dynamic_team}(b). With no subsequent communication, the team continues to explore new TSRs and discovers three additional target instances, as shown in Fig.~\ref{fig:dynamic_team}(d). The above observations show that the combination of search clues accumulated through TSR and the distributed collaboration mechanism can effectively support the search behavior of newly added members and maintain the continuity of search after teammates are lost.

\subsection{Comparison with Existing Methods}

\begin{table*}[!t]
\caption{Comparison of multi-instance target search
under limited travel budgets.}
\label{tab:multi_instance}
\centering
\scriptsize
\setlength{\tabcolsep}{0pt}
\begin{tabular*}{\textwidth}{@{\extracolsep{\fill}}llccccc@{}}
\toprule
Category & Method & Found $\uparrow$ & Recall (\%) $\uparrow$ & TTFT (s) $\downarrow$ & Overlap (\%) $\downarrow$ & Data (MB) $\downarrow$ \\
\midrule
\multicolumn{7}{c}{\textbf{Outdoor environments (Campus, Factory, and Forest)}} \\
\midrule
\categorycell{categoryExploration}{Exploration-based}
  & RRT Exploration & 61.2 $\pm$ 35.04 & 28.87 $\pm$ 16.53 & 86.77 $\pm$ 52.58 & 45.61 $\pm$ 10.32 & 26387.46 $\pm$ 3495 \\
\categorycell{categoryExploration}{}
  & M-TARE & 66.2 $\pm$ 33.07 & 31.23 $\pm$ 15.60 & 87.56 $\pm$ 54.39 & 38.64 $\pm$ 6.74 & \textbf{14.91 $\pm$ 0.62} \\
\categorycell{categoryIndependent}{Independent search}
  & Multi-ApexNav & 73.8 $\pm$ 22.31 & 34.81 $\pm$ 10.52 & 110.72 $\pm$ 79.17 & 39.94 $\pm$ 17.90 & -- \\
\categorycell{categoryCooperative}{}
  & Co-NavGPT & 47.0 $\pm$ 29.15 & 22.17 $\pm$ 13.75 & 212.53 $\pm$ 89.43 & 43.37 $\pm$ 8.03 & 35897.33 $\pm$ 4873 \\
\categorycell{categoryCooperative}{Cooperative search}
  & MCoCoNav & 79.6 $\pm$ 17.98 & 37.55 $\pm$ 8.48 & 572.29 $\pm$ 246.44 & 51.17 $\pm$ 7.36 & 37534.31 $\pm$ 5487 \\
\categorycell{categoryCooperative}{}
  & \textbf{Ours} & \textbf{136.2 $\pm$ 27.2} & \textbf{64.25 $\pm$ 12.83} & \textbf{68.37 $\pm$ 37.51} & \textbf{18.85 $\pm$ 8.69} & 75.28 $\pm$ 1.94 \\
\cmidrule{1-7}
\categorycell{categoryExploration}{Exploration-based} & M-TARE (20\,m) & 54.6 $\pm$ 22.47 & 25.75 $\pm$ 10.60 & 95.25 $\pm$ 28.70 & 46.94 $\pm$ 6.98 & \textbf{2.19 $\pm$ 0.87} \\
\categorycell{categoryCooperative}{Cooperative search} & \textbf{Ours (20\,m)} & \textbf{121.2 $\pm$ 19.86} & \textbf{57.17 $\pm$ 9.37} & \textbf{75.92 $\pm$ 19.80} & \textbf{25.37 $\pm$ 7.12} & 11.13 $\pm$ 2.84 \\
\midrule
\multicolumn{7}{c}{\textbf{Indoor environments (MP3D)}} \\
\midrule
\categorycell{categoryExploration}{Exploration-based} & RRT Exploration & 318.2 $\pm$ 85.64 & 40.79 $\pm$ 10.98 & 50.13 $\pm$ 19.65 & 46.11 $\pm$ 6.24 & 4231.36 $\pm$ 704 \\
\categorycell{categoryIndependent}{Independent search}
  & Multi-ApexNav & 304.8 $\pm$ 59.87 & 39.08 $\pm$ 7.68 & 46.21 $\pm$ 12.79 & 82.86 $\pm$ 5.63 & -- \\
\categorycell{categoryCooperative}{}
  & Co-NavGPT & 339.0 $\pm$ 58.90 & 43.46 $\pm$ 7.55 & 80.76 $\pm$ 13.64 & 43.49 $\pm$ 6.18 & 8310.86 $\pm$ 922 \\
\categorycell{categoryCooperative}{Cooperative search}
  & MCoCoNav & 375.4 $\pm$ 46.39 & 48.13 $\pm$ 5.95 & 78.45 $\pm$ 18.55 & 51.42 $\pm$ 7.26 & 9312.52 $\pm$ 1165 \\
\categorycell{categoryCooperative}{}
  & \textbf{Ours} & \textbf{418.8 $\pm$ 34.71} & \textbf{53.69 $\pm$ 4.45} & \textbf{39.19 $\pm$ 16.80} & \textbf{35.96 $\pm$ 4.95} & \textbf{42.06 $\pm$ 3.01} \\
\cmidrule{1-7}
\categorycell{categoryCooperative}{Cooperative search}
  & \textbf{Ours (10\,m)} & 398.4 $\pm$ 40.65 & 51.08 $\pm$ 5.21 & 41.08 $\pm$ 17.39 & 45.83 $\pm$ 4.09 & 21.5 $\pm$ 2.64 \\
 \bottomrule
\end{tabular*}
\vspace{2pt}
\begin{minipage}{\textwidth}
\scriptsize
Results are reported as mean $\pm$ standard deviation over
five runs, with team travel budgets of 500~m in UE and
300~m in MP3D. Unless otherwise specified, communication is
unrestricted where applicable. Multi-ApexNav performs
independent search.
\end{minipage}
\end{table*}

\begin{table}[!t]
\centering
\caption{Multi-instance search recall (\%) across UE
environments.}
\label{tab:scene_wise}
\renewcommand{\arraystretch}{1.12}
\setlength{\tabcolsep}{0pt}
\footnotesize
\newcommand{\scenecategorycell}[2]{%
  \begingroup\setlength{\fboxsep}{0pt}%
  \makebox[1.03in][l]{%
    \rlap{\raisebox{-3.4pt}[0pt][0pt]{%
      \colorbox{#1}{\makebox[1.03in][l]{\rule{0pt}{12.4pt}}}}}%
    \hspace{2pt}#2}%
  \endgroup}
\begin{tabular*}{\columnwidth}{@{\extracolsep{\fill}}llccc@{}}
\toprule
Category & Method & Campus $\uparrow$ & Factory $\uparrow$ & Forest $\uparrow$ \\
\midrule
\scenecategorycell{categoryExploration}{Exploration-based}
  & RRT Exploration & 29.7 & 30.0 & 25.0 \\
\scenecategorycell{categoryExploration}{}
  & M-TARE & 34.2 & 20.0 & 32.5 \\
\scenecategorycell{categoryIndependent}{Independent search}
  & Multi-ApexNav & 34.7 & 47.5 & 22.5 \\
\scenecategorycell{categoryCooperative}{}
  & Co-NavGPT & 23.5 & 17.5 & 22.5 \\
\scenecategorycell{categoryCooperative}{Cooperative search}
  & MCoCoNav & 39.8 & 40.0 & 27.5 \\
\scenecategorycell{categoryCooperative}{}
  & \textbf{Ours} & \textbf{56.8} & \textbf{72.5} & \textbf{80.5} \\
\cmidrule{1-5}
\scenecategorycell{categoryExploration}{Exploration-based} & M-TARE (20\,m) & 27.0 & 20.0 & 27.5 \\
\scenecategorycell{categoryCooperative}{Cooperative search} & \textbf{Ours (20\,m)} & \textbf{52.4} & \textbf{62.5} & \textbf{67.5} \\
\bottomrule
\end{tabular*}
\vspace{2pt}
\begin{flushleft}
\footnotesize
Entries denote Recall@Budget (\%) over five runs. The campus, factory, and forest
scenes contain 132, 40, and 40 target instances per run, respectively. Values
are calculated from the corresponding aggregate numbers of targets found.
\end{flushleft}
\end{table}

\subsubsection{Baseline Methods}

Five baselines are considered, covering geometry-driven
exploration, independent semantic search, and cooperative
semantic navigation. The RRT Exploration baseline uses
sampling-based frontier exploration based on the multi-tree
method of Umari and Mukhopadhyay~\cite{umari2017rrtexploration}, while
M-TARE~\cite{cao2023mtare} coordinates robots through
coarse-grained spatial information sharing and active
pursuit for communication. Multi-ApexNav is constructed
by running ApexNav~\cite{zhang2025apexnav} independently
on each robot. Co-NavGPT~\cite{yu2023conavgpt} employs
a centralized language-model-based planner for frontier
assignment, whereas MCoCoNav~\cite{shen2025mcoconav}
uses multimodal reasoning and a shared semantic map
for frontier selection and revisitation.

For multi-instance search, exploration-based methods
record encountered targets, while single-instance
navigation methods resume search after each discovered
instance is excluded. All re-evaluated methods use the same target confirmation
criteria within each environment,
while retaining their original planning and
coordination mechanisms. Communication costs are measured using the
same accounting protocol across methods. M-TARE and CoSeek
are additionally evaluated under a 20\,m communication
range in UE. For single-instance evaluation on the Habitat benchmarks, published results of Greedy, Random Sampling, and Multi-SemExp are also included.

\subsubsection{Multi-Instance Target Search Comparison}
\label{sec:multi_instance_comparison}

\begin{figure*}[!t]
\centering
\includegraphics[width=0.90\textwidth]{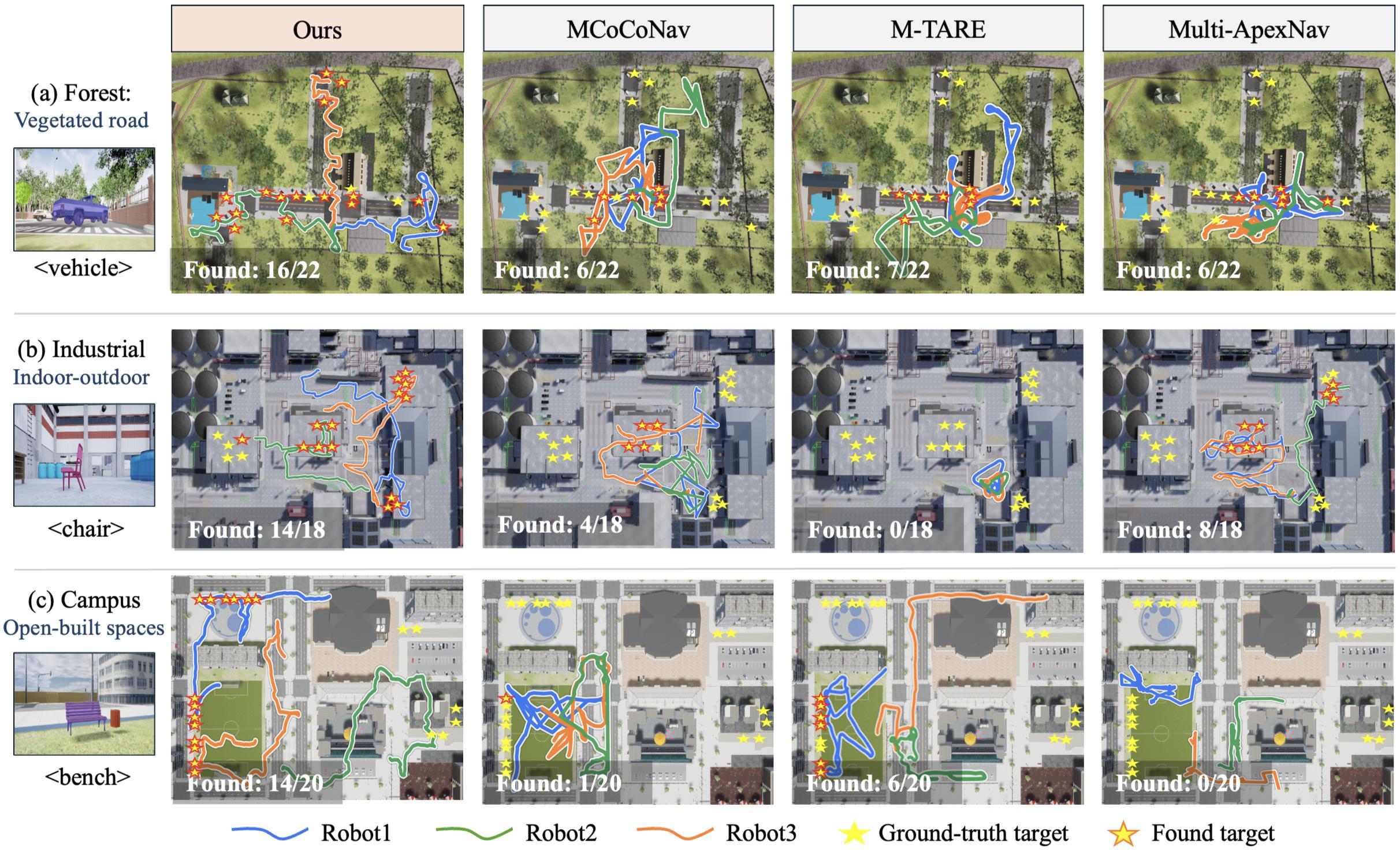}
\caption{Qualitative comparison of multi-instance target search
in (a) forest, (b) factory, and (c) campus environments.
Colored curves denote individual robot trajectories.
Yellow stars indicate ground-truth target locations, with
red outlines marking discovered instances.}
\label{fig:comparison}
\end{figure*}

Under unrestricted communication, CoSeek achieves the highest mean recall and the lowest search overlap in
both UE and MP3D, as shown in Table~\ref{tab:multi_instance}. Compared with MCoCoNav, the strongest baseline in terms of recall, CoSeek improves recall by 26.70 and 5.56 percentage points in UE and MP3D, respectively. These improvements, together with the reduction in search overlap, indicate a more effective utilization of the team travel budget.

Among the exploration-based methods, M-TARE reduces search overlap relative to RRT Exploration, but achieves
only a modest improvement in recall. Although explicit spatial coordination improves exploration efficiency,
geometric exploration opportunities do not necessarily correspond to promising target search opportunities.
This distinction is particularly evident in environments with uneven target distributions. In the factory search
illustrated in Fig.~\ref{fig:comparison}, M-TARE remains largely concentrated near the starting area, whereas CoSeek extends its search into different buildings and discovers 14 of the 18 chair instances. By continually assessing regional search prospects using accumulated target evidence, CoSeek directs more search effort toward target-relevant
regions. As shown in Table~\ref{tab:scene_wise}, the resulting recall advantage is particularly pronounced in the factory and forest environments.

The benefits of semantic guidance, however, are not
fully realized without effective coordination.
Multi-ApexNav exploits target-related semantic cues but
makes search decisions independently, resulting in
considerable search overlap, particularly in MP3D,
where the overlap reaches 82.86\%. MCoCoNav incorporates
shared semantic and historical information into individual
robot decisions, yet substantial spatial redundancy
remains, as illustrated by the campus search in Fig.~\ref{fig:comparison}(c).
CoSeek instead jointly considers regional target beliefs
and robot-dependent access costs when allocating search
regions. As illustrated by the forest search in Fig.~\ref{fig:comparison}(a),
the robots preferentially investigate road-associated
regions while distributing their search effort along
different road branches, allowing spatially separated
groups of vehicles to be discovered within the same
travel budget. This illustrates the complementary roles
of target belief reasoning and coordinated task allocation
in persistent multi-instance search.

CoSeek also achieves the lowest mean TTFT among
successful episodes in both environments. For Co-NavGPT
and MCoCoNav, repeated VLM inference introduces
considerable decision latency, with average high-level
decision times of 27~s and 51~s, respectively, in our
implementations. In contrast, CoSeek maintains
incrementally updated regional beliefs and completes
high-level decision making in approximately 30~ms.
This facilitates frequent revision of search assignments
as new evidence and teammate information become available,
which is particularly desirable for persistent search.

The recall advantage of CoSeek is maintained under
limited communication. As shown in Table~\ref{tab:multi_instance}, restricting
the communication range to 20~m in UE retains 89.0\%
of the recall achieved under unrestricted communication
while requiring only 14.8\% of the transmitted data
volume. In MP3D, reducing the communication range to
10~m increases search overlap, but recall decreases
only from 53.69\% to 51.08\%. Despite less frequent
information exchange, previously integrated search
evidence remains available for subsequent belief revision
and task allocation, reducing the dependence of
target-directed search on continuous connectivity.

CoSeek also reduces the transmitted data volume by at
least two orders of magnitude relative to the map-sharing
baselines under unrestricted communication. Although
M-TARE requires less communication by exchanging
coarse-grained geometric exploration states, CoSeek
achieves substantially higher recall under the same
20~m communication constraint, with 57.17\% compared
with 25.75\% for M-TARE. These results indicate the
importance of the information exchanged for semantic
target search. By communicating compact regional
evidence and task commitments, CoSeek supports both
target belief inference and complementary task allocation
without requiring continuous exchange of detailed
environmental maps.

\begin{table}[!t]
\caption{Single-instance target search on the Habitat benchmarks.}
\label{tab:habitat_benchmark}
\centering
\begin{tabular}{lcccc}
\toprule
\multirow{2}{*}{\textbf{Method}}
& \multicolumn{2}{c}{\textbf{HM3D\_v0.2}}
& \multicolumn{2}{c}{\textbf{MP3D}} \\
\cmidrule(r){2-3}
\cmidrule(l){4-5}
& SR (\%) $\uparrow$
& SPL $\uparrow$
& SR (\%) $\uparrow$
& SPL $\uparrow$ \\
\midrule
\multicolumn{5}{l}{\textit{Original perception settings}} \\
Greedy          & 61.1 & 0.328 & 40.6 & 0.225 \\
Random Sampling & 63.6 & 0.336 & 43.5 & 0.281 \\
Multi-SemExp    & 61.2 & 0.327 & --   & --    \\
\midrule
\multicolumn{5}{l}{\textit{Ground-truth semantic segmentation}} \\
Co-NavGPT       & 75.7 & 0.448 & --   & --    \\
MCoCoNav        & \textbf{87.2} & 0.464 & 65.5 & 0.410 \\
\textbf{Ours}   & 85.3 & \textbf{0.481}
                       & \textbf{68.4} & \textbf{0.452} \\
\bottomrule
\end{tabular}

\vspace{2pt}
\begin{minipage}{\columnwidth}
\footnotesize
Baseline values are from Table~1 of~\cite{shen2025mcoconav}.
The perception settings are those reported for each baseline.
\end{minipage}
\end{table}

\subsubsection{Evaluation on Standard ObjectNav Benchmarks}
CoSeek is additionally evaluated on the standard HM3D
and MP3D ObjectNav benchmarks. As shown in Table~\ref{tab:habitat_benchmark},
CoSeek achieves the highest SPL on both benchmarks
under ground-truth semantic segmentation. Relative to
MCoCoNav, higher SPL is achieved with a slightly lower
SR on HM3D, whereas both metrics improve on MP3D.
These results indicate that the
regional search strategy remains competitive even
when only a single target instance is sought.

\subsection{Mechanism Analysis and Ablation}
\subsubsection{Target-Directed Belief Reasoning}
The scene-prior, far-field, and negative-evidence
ablations set the corresponding log-odds component
to zero. In \emph{w/o Belief Guidance}, $\lambda_p=0$
in Eq.~\eqref{eq:belief-guided-utility}.
As shown in Table~\ref{tab:ablation_study}, compared with search without belief guidance, the full
method discovers 42.4\% more target instances while
reducing the travel distance to first discovery by
approximately 46\%.
The individual evidence ablations reveal distinct roles
of the three evidence sources in guiding search.
Removing the scene prior results in the largest recall
reduction among the individual evidence ablations,
despite achieving the lowest search overlap. This
indicates that spatially dispersed exploration alone
is insufficient for effective target search without
appropriate prioritization of target-relevant regions.
While scene context provides broad spatial guidance,
far-field observations further discriminate among regions
with similar contextual relevance. Incorporating such
evidence reduces the travel distance to first discovery
by 26.3\%, demonstrating the benefit of exploiting
prospective visual cues before reliable target
localization is available.
Negative evidence, in contrast, has a relatively small
effect on first-discovery efficiency but improves final
recall from 47.27\% to 52.42\%. By attenuating regional
beliefs in response to unsuccessful searches, negative
evidence allows shared TSR states to better reflect
the remaining search prospects of previously investigated
regions, thereby guiding robots to search in more promising areas during intervals of communication.

\begin{table}[!t]
\centering
\caption{Component ablation of TSR belief reasoning in the campus
environment. Results are averaged over five runs.}
\label{tab:ablation_study}
\scriptsize
\renewcommand{\arraystretch}{1.12}
\setlength{\tabcolsep}{1.4pt}
\begin{tabular}{@{}lccccc@{}}
\toprule
Variant
& Found $\uparrow$
& \makecell{Recall@\\500\,m (\%) $\uparrow$}
& TTFT (s) $\downarrow$
& \makecell{Dist@FT\\(m) $\downarrow$}
& Overlap (\%) $\downarrow$ \\
\midrule
w/o Scene Prior & 52.4 & 39.70 & 77.80 & 78.48 & \textbf{20.76} \\
w/o Far-Field Evidence & 64.8 & 49.09 & 63.59 & 70.26 & 27.19 \\
w/o Negative Evidence & 62.4 & 47.27 & 56.87 & 55.79 & 25.01 \\
w/o Belief Guidance & 48.6 & 36.82 & 98.94 & 95.83 & 28.26 \\
\textit{Ours} & \textbf{69.2} & \textbf{52.42} & \textbf{55.26} & \textbf{51.79} & 24.58 \\
\bottomrule
\end{tabular}
\end{table}

\begin{figure}[!t]
\centering
\includegraphics[width=0.30\textwidth]{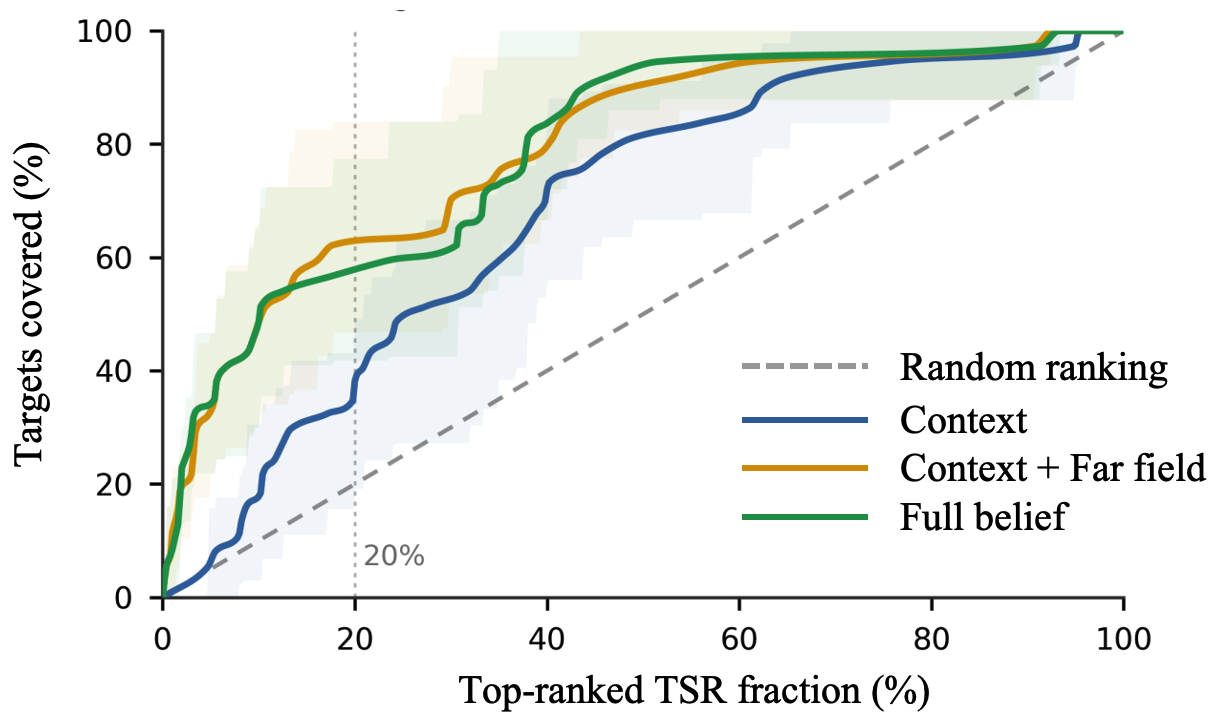}
\caption{Target coverage as a function of the fraction of
top-ranked candidate TSRs. TSRs are ranked by regional belief
immediately before the first direct observation of each
discovered target instance. Shaded bands denote pointwise
95\% bootstrap confidence intervals, and the dashed diagonal
indicates random ranking.}
\label{fig:belief_quality}
\end{figure}

\subsubsection{Belief-Guided Search Prioritization}

\begin{figure}[!t]
\centering
\includegraphics[width=0.46\textwidth]{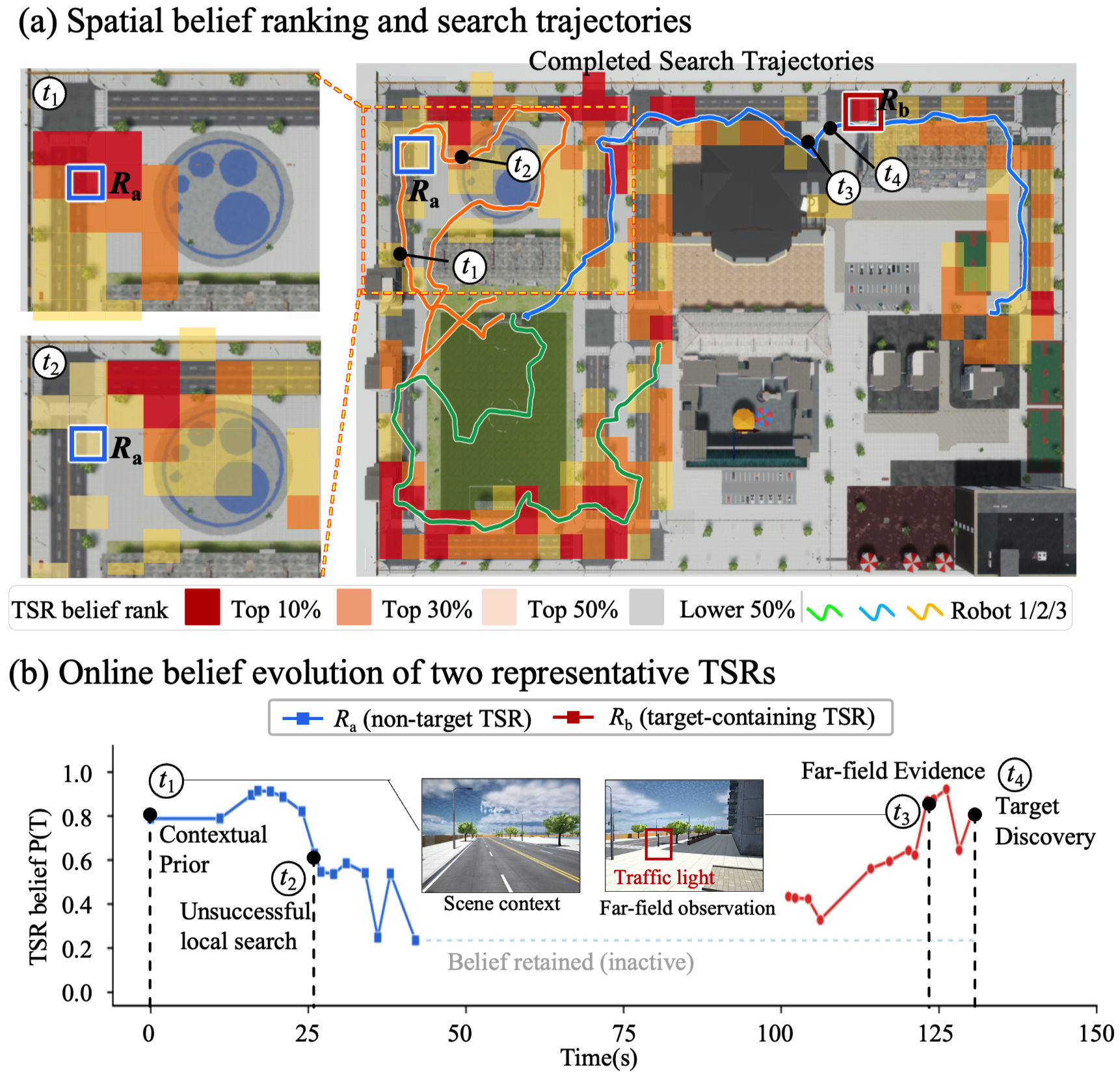}
\caption{Spatial and temporal evolution of regional target beliefs in a representative traffic-light search task. (a) Spatial distribution of TSR belief rankings and team search trajectories, with local insets illustrating changes in the ranking of $R_a$. (b) Online belief evolution of a non-target TSR ($R_a$) and a target-containing TSR ($R_b$) in response to contextual, far-field, and negative evidence.}
\label{fig:belief_evolution}
\end{figure}

The ability of regional beliefs to discriminate among search opportunities is examined by ranking target-containing TSRs. Each discovered target instance contributes one evaluation
sample, given by the normalized belief rank of its containing
TSR immediately before its first direct visual observation. 
Fig.~\ref{fig:belief_quality} presents the empirical
cumulative distribution of these ranks, showing the
fraction of evaluated target instances covered by the
top-ranked candidate TSRs.
With contextual evidence alone, approximately 35\% of
the evaluated target instances are associated with the
top 20\% of candidate TSRs. Incorporating far-field
evidence increases this proportion to approximately
60\%, indicating that prospective visual cues provide
additional spatial discrimination beyond scene-level
associations. The incorporation of negative evidence
largely preserves this ranking performance while
allowing regional beliefs to account for previous
unsuccessful search outcomes.

The evolution of regional beliefs further reveals how search priorities are refined as evidence accumulates. In the representative traffic-light search illustrated in Fig.~\ref{fig:belief_evolution}, the TSR $R_a$ initially ranks among the top 10\% due to the strong contextual association between roads and traffic lights. As local search proceeds without target discovery, its belief and relative ranking progressively decrease. The revised belief is retained even after $R_a$ becomes inactive, preserving the accumulated search outcome beyond the current observation range. Meanwhile, far-field observations strengthen the belief of the target-containing TSR $R_b$ prior to its discovery at $t_4$. Through such persistent belief revision, search efforts can be progressively redirected from regions with diminishing search prospects toward those supported by newly acquired evidence.

\subsubsection{Belief Integration and Complementary Coordination}

\begin{table}[!t]
\centering
\caption{Ablation of belief integration and distributed
coordination in the campus environment. All variants are
evaluated on 11 target-query tasks with a team travel budget
of 500~m. Results are averaged over five runs.}
\label{tab:decision_ablation}
\scriptsize
\renewcommand{\arraystretch}{1.12}
\setlength{\tabcolsep}{1.4pt}
\begin{tabular*}{\columnwidth}{@{\extracolsep{\fill}}lcccc@{}}
\toprule
Variant
& \makecell{Recall(\%) $\uparrow$}
& TTFT (s) $\downarrow$
& \makecell{Overlap\\(\%) $\downarrow$}
& \makecell{Near-region\\conflict (\%) $\downarrow$} \\
\midrule
Direct Belief Fusion & 47.58 & 57.93 & 29.37 & 2.83 \\
w/o Teammate Commitment & 40.15 & \textbf{54.38} & 32.91 & 3.04 \\
Independent Decision & 38.48 & 85.97 & 54.31 & 17.85 \\
\textit{Ours} & \textbf{52.42} & 55.26 & \textbf{24.58} & \textbf{2.70} \\
\bottomrule
\end{tabular*}
\end{table}

Three variants are considered to examine the effects of
belief integration and complementary coordination.
In \emph{Direct Belief Fusion}, component-wise evidence
integration is replaced by equal-weight averaging of the
log-odds of source-specific regional beliefs, while the
remaining mechanisms are retained. In \emph{w/o Teammate
Commitment}, the commitment weight $\lambda_s$ in
Eq.~\eqref{eq:robot_tsr_cost} is set to zero. In
\emph{Independent Decision}, TSR state integration is
retained, but each robot independently maximizes its
search utility without joint assignment or commitment-aware
coordination. To characterize decision-level
spatial conflicts, the near-region conflict rate is measured
as the proportion of executed TSR selections whose centers
are within 8\,m of those concurrently pursued by other
robots.

Compared with \emph{Direct Belief Fusion}, component-wise
evidence integration improves recall by 4.84 percentage
points while reducing search overlap, as shown in
Table~\ref{tab:decision_ablation}. Direct averaging of regional log-odds may
attenuate informative evidence acquired by individual
robots, limiting the ability of intermittent information
exchange to mitigate discrepancies in regional search
value assessments. By preserving the distinct roles of
individual evidence components, CoSeek better exploits
complementary search information acquired across robots.
Removing teammate commitments has little effect on TTFT
but reduces final recall from 52.42\% to 40.15\% and
increases search overlap, as the latest reported
assignments of disconnected teammates are no longer
considered in subsequent task allocation.
The effect of joint assignment is further revealed by
comparing \emph{Independent Decision} with
\emph{w/o Teammate Commitment}. With teammate commitments
disabled in both variants, further removing joint
assignment increases the near-region conflict rate
from 3.04\% to 17.85\%. Even with shared regional search
information, independent utility maximization may direct
multiple robots toward the same or nearby promising
regions.

\subsection{Real-World Evaluation}

\begin{figure}[!t]
\centering
\includegraphics[width=0.48\textwidth]{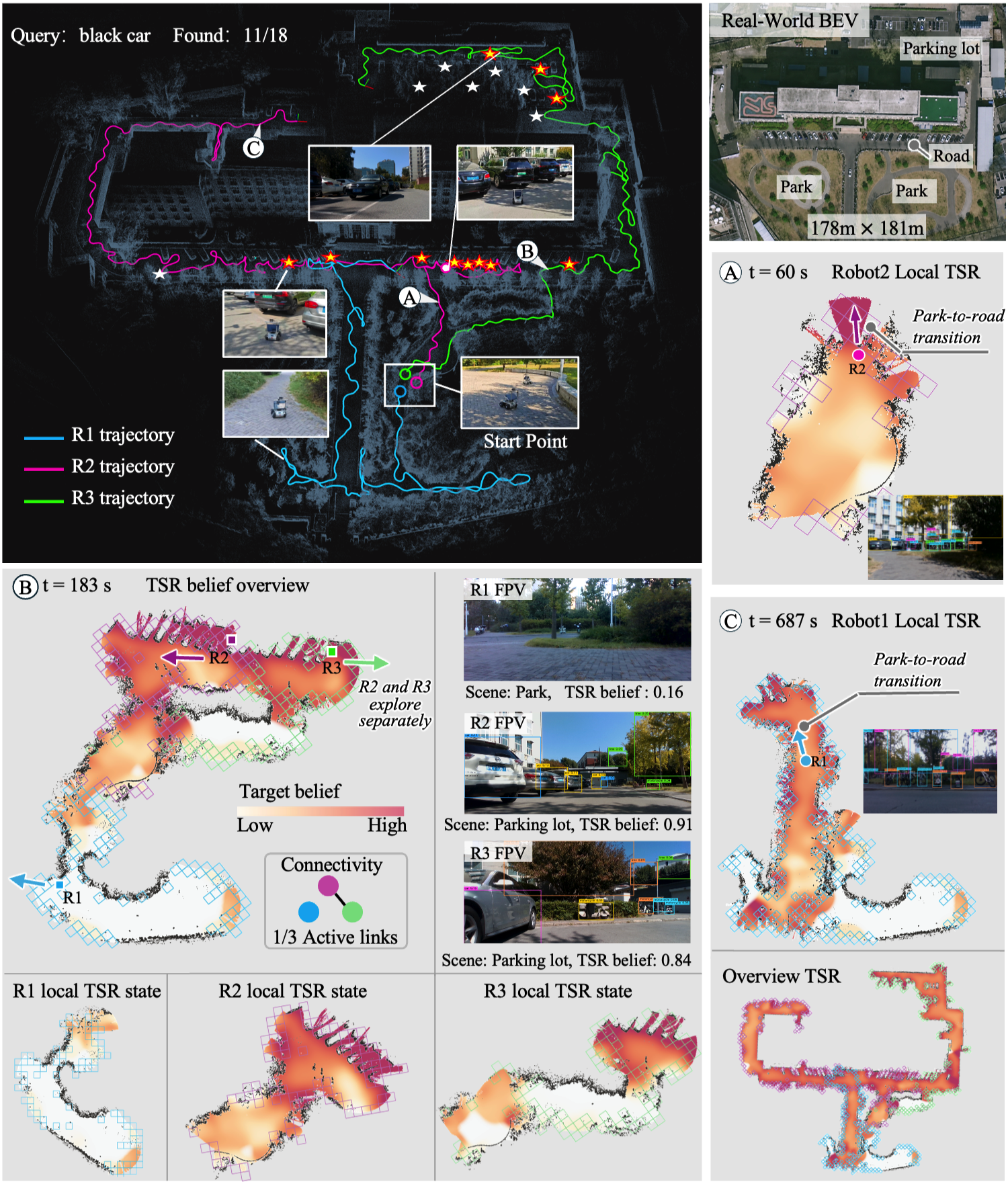}
\caption{Large-scale real-world search for black cars.
Team trajectories, first-person observations, and local TSR
belief maps illustrate the evolution of belief-guided search
under intermittent communication.}
\label{fig:real_world_campus}
\end{figure}

\subsubsection{Experimental Setup}
CoSeek is deployed on a team of three ground robots, each equipped 
with an NVIDIA Jetson AGX Orin 64~GB onboard computer, a Livox MID-360 
LiDAR, an RGB camera, and a wireless mesh communication module. 
FAST-LIO~\cite{xu2021fastlio} is employed for localization and mapping. 
The camera has a horizontal field of view of approximately $70^\circ$, 
while LiDAR observations are restricted to a horizontal field of view 
of $150^\circ$ and a sensing range of 8\,m. To accommodate onboard 
computational constraints, NanoOWL~\cite{nanoowl} and 
NanoSAM~\cite{nanosam} are employed for open-vocabulary object 
detection and instance segmentation, respectively, while BLIP is 
retained for scene description. All online perception, mapping, belief updating,
and planning modules are executed onboard each
robot. Inter-robot communication range is
limited in software to 30~m, and further reduced to
10~m for the fire extinguisher box search. The search outcomes and spatial extent of the four
real-world deployments are summarized in
Table~\ref{tab:real_world_results}.

\subsubsection{Large-Scale Persistent Target Search}
A large-scale black-car search is conducted in a 178~m $\times$ 181~m campus area encompassing a park,
roads, and multiple parking areas. Three robots start from a common region within the park.
As illustrated in Fig.~\ref{fig:real_world_campus}, differences in locally acquired evidence give rise to different regional search preferences. At $t=60$~s, Robot~2 extends its search from the park toward the road, where contextual and far-field evidence supports a target belief of 0.83 for its selected TSR. The other two robots continue to investigate regions within the park.
By $t=183$~s, six target instances have been discovered. Although Robots~2 and~3 encounter highly target-relevant
parking areas, their search effort is distributed between different TSRs, and they subsequently proceed
in opposite directions. As the robots disperse, all
communication links are eventually lost. Nevertheless,
the robots continue to revise regional beliefs based
on local observations and previously exchanged evidence,
as further illustrated by the park-to-road transition
of Robot~1 at $t=687$~s.
The team ultimately discovers 11 of the 18 annotated
target instances over a cumulative travel distance
of 1169.7~m, with a total transmitted data volume of
20.1~MB.

\begin{figure}[!t]
\centering
\includegraphics[width=0.47\textwidth]{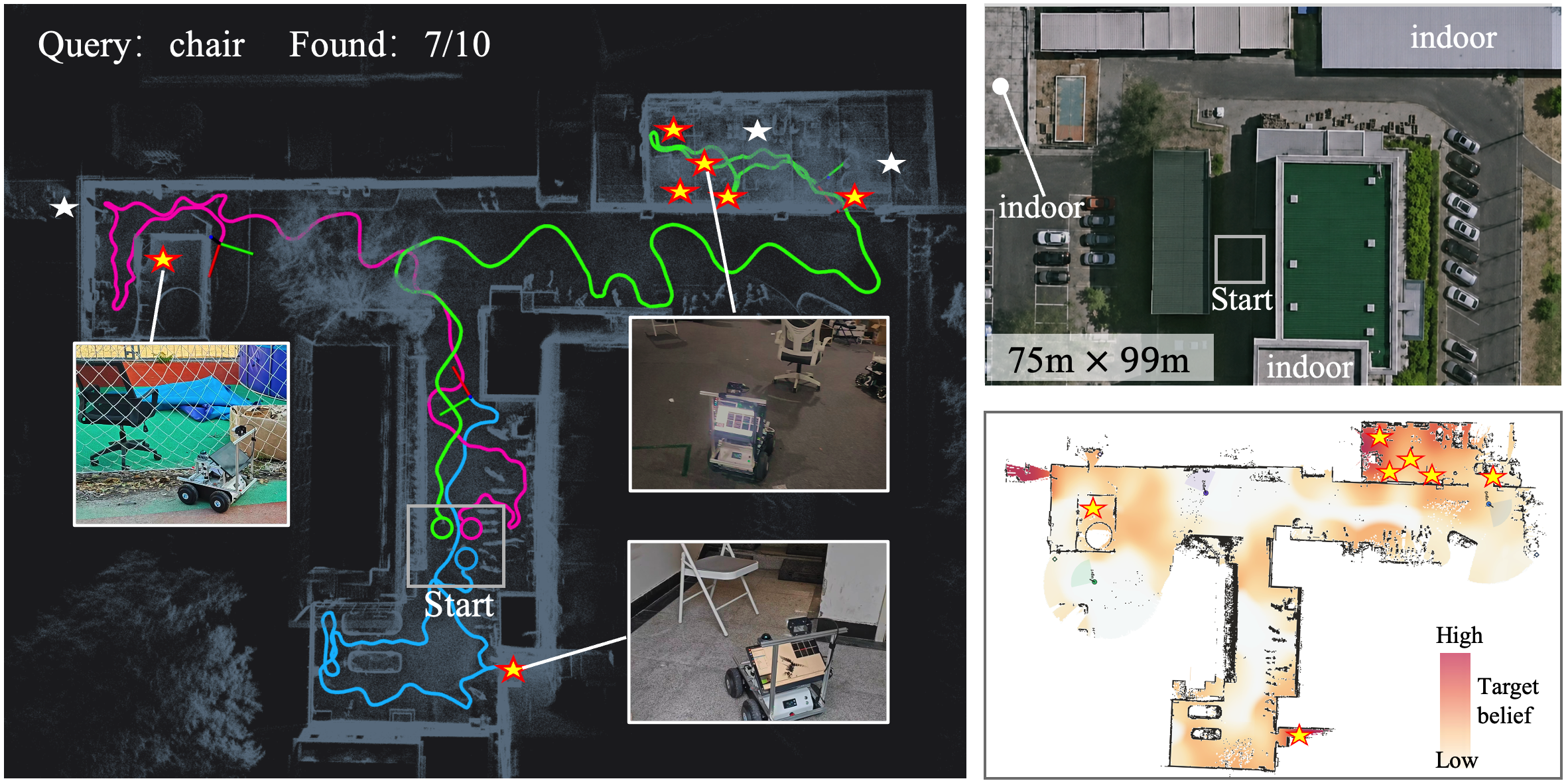}
\caption{Real-world multi-robot chair search across connected
outdoor and indoor spaces. Colored curves denote robot
trajectories, and stars with red outlines indicate discovered
target instances.}
\label{fig:real_world_chair}
\end{figure}

\begin{figure}[!t]
\centering
\includegraphics[width=0.47\textwidth]{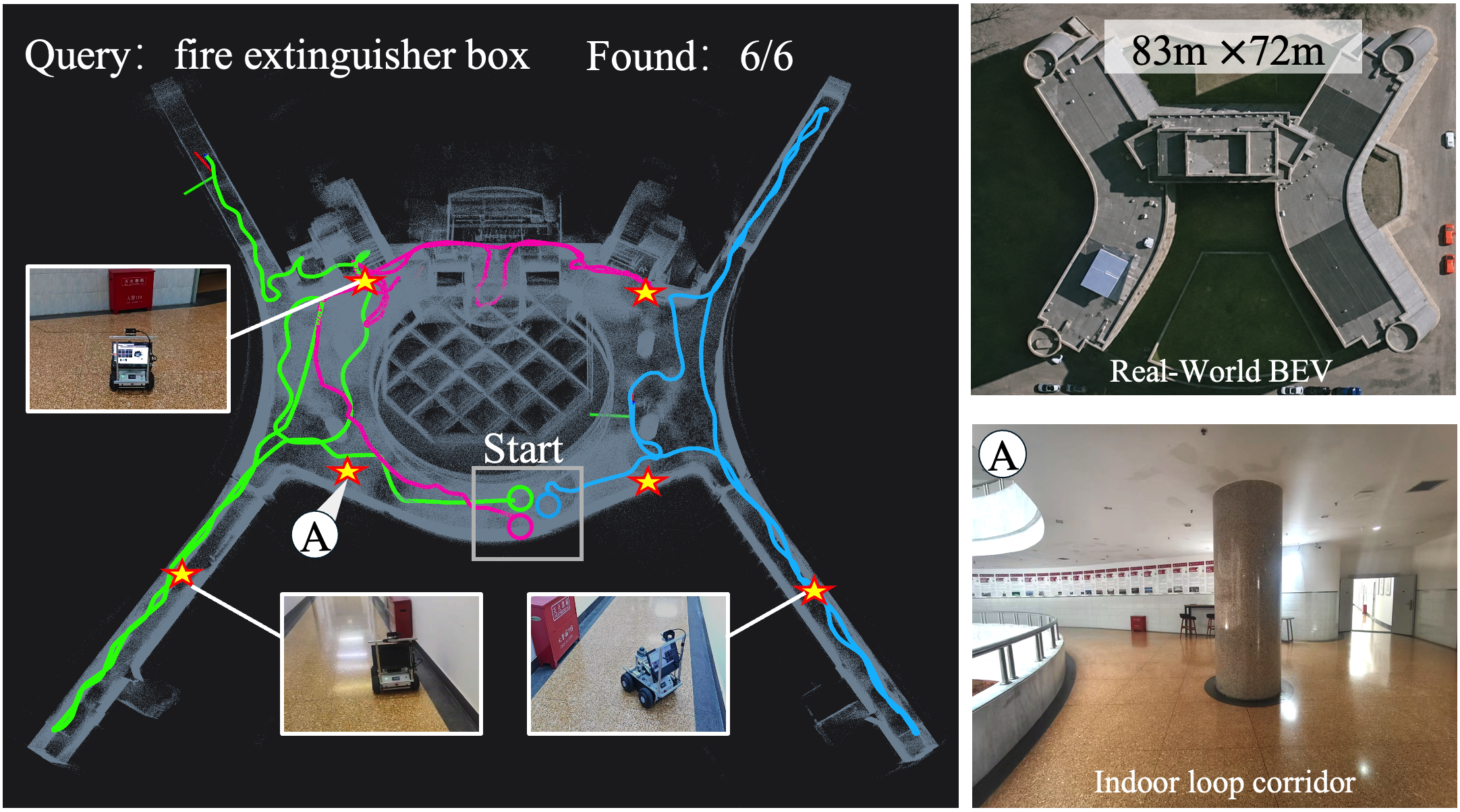}
\caption{Real-world search for fire extinguisher boxes
in an indoor environment with interconnected corridors.
Colored curves denote robot trajectories, and stars mark
discovered target instances.}
\label{fig:real_world_fire}
\end{figure}

\subsubsection{Search Across Diverse Spatial Structures}
Further deployments examine belief-guided search across
different spatial structures. In the chair-search
experiment shown in Fig.~\ref{fig:real_world_chair}, three robots start from
a common outdoor region and progressively extend their
search along outdoor passages into different buildings.
The resulting trajectories and regional belief map
illustrate target-directed search across indoor--outdoor
transitions, with seven of the ten annotated chair
instances discovered.
The indoor environment in Fig.~\ref{fig:real_world_fire} presents a different
coordination challenge, where robot motion is constrained
by a central hall and interconnected corridors. Despite
partially shared trajectories during the early stages
of search, the robots subsequently distribute their
search effort across different branches, with one
investigating the central hall and the other two
searching corridors on opposite sides. All six fire
extinguisher boxes are discovered within 250.2~s under
a communication range of 10~m.
These deployments illustrate how complementary search
adapts to different spatial structures by accounting
for both regional target relevance and available
navigation opportunities.

\begin{figure}[!t]
\centering
\includegraphics[width=0.47\textwidth]{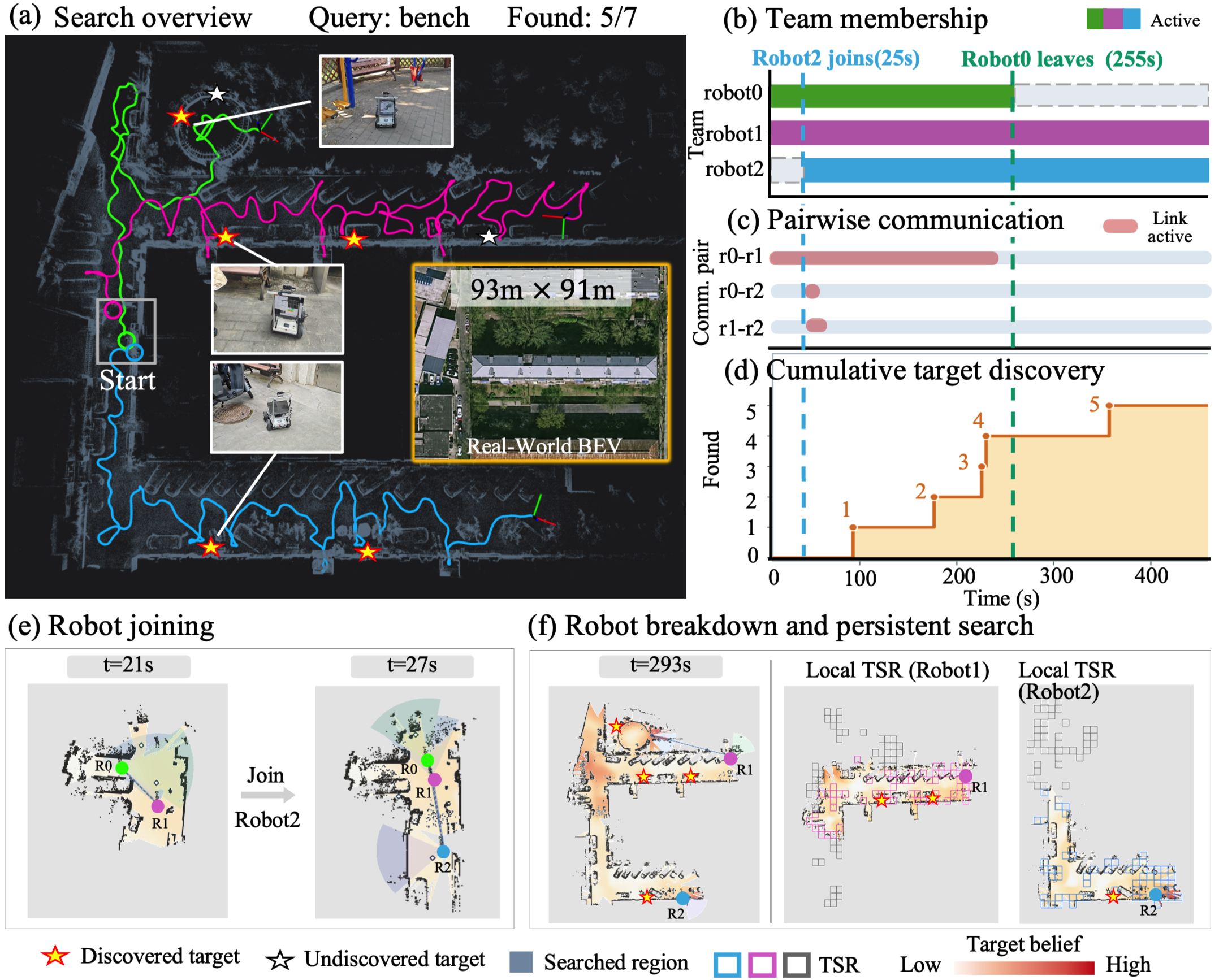}
\caption{Real-world bench search under dynamic team membership
and limited communication.
(a) Search trajectories and target discoveries.
(b) Team membership. (c) Pairwise connectivity.
(d) Cumulative target discoveries.
(e) TSR states during robot joining.
(f) Local TSR states and continued search after robot
withdrawal. Robot 2 joins at $t=25$~s, and Robot 0 is
withdrawn at $t=255$~s.}
\label{fig:real_world_dynamic}
\end{figure}

\subsubsection{Adaptation to Dynamic Team Membership}

The continuity of decentralized search under changing
team membership is further examined in the real-world
bench-search experiment in Fig.~\ref{fig:real_world_dynamic}. Robots~0 and~1
initially conduct the search, and Robot~2 joins the
team at $t=25$~s. As illustrated in Fig.~\ref{fig:real_world_dynamic}(e), the
newly joined robot acquires previously accumulated TSR
states during a brief period of connectivity, allowing
existing search knowledge to be incorporated into its
local decision making. Robot~2 subsequently extends
its search toward the southern part of the environment,
complementing the search of Robots~0 and~1 along the
other two branches, as shown in Fig.~\ref{fig:real_world_dynamic}(a).
Robot~0 is withdrawn at $t=255$~s after losing
communication with its teammates, as shown in Fig.~\ref{fig:real_world_dynamic}(b)
and (c). The regional information previously exchanged
by Robot~0 remains available to the remaining robots
through their local TSR states, as illustrated in
Fig.~\ref{fig:real_world_dynamic}(f). Without further communication, Robots~1
and~2 continue to investigate different regions and
discover an additional target instance, bringing the
total number of discoveries to five, as shown in
Fig.~\ref{fig:real_world_dynamic}(d).
Consistent with the simulation results in Fig.~\ref{fig:dynamic_team},
this deployment illustrates how accumulated search
knowledge can be reused by newly joined robots and
remain available after the departure of the robots
that originally provided it.

On the Jetson AGX Orin, semantic perception operates
at 1.2~Hz, while TSR state updating and cooperative
decision making require an average of 106.9~ms and
32.8~ms, respectively. Both computation times are
well below the semantic perception period, allowing
regional beliefs and search assignments to be updated
onboard as new semantic observations become available.

\begin{table}[!t]
\centering
\caption{Multi-instance target search performance
in real-world experiments.}
\label{tab:real_world_results}
\scriptsize
\renewcommand{\arraystretch}{1.15}
\setlength{\tabcolsep}{2pt}
\begin{tabular*}{\columnwidth}
{@{\extracolsep{\fill}}lcccc@{}}
\toprule
Target
& Found
& \makecell{Explored area(m$^2$)}
& \makecell{Time(s)}
& \makecell{Distance(m)} \\
\midrule
Black car & 11/18 & 8435.8 & 736.7 & 1169.7 \\
Chair & 7/10 & 1638.1 & 295.3 & 393.3 \\
\makecell[l]{Fire extinguisher box}
& 6/6 & 849.9 & 250.2 & 402.7 \\
Bench & 5/7 & 1786.7 & 475.5 & 504.2 \\
\bottomrule
\end{tabular*}

\vspace{1mm}
\parbox{\columnwidth}{\scriptsize
Found reports the number of discovered instances out of
the annotated total. Explored area and travel distance
are measured at the team level.}
\end{table}

\section{Discussion}
\subsection{Parameter Sensitivity}
We examine the sensitivity of persistent multi-instance search to the spatial granularity of TSRs and the relative weighting of target belief and travel cost. All experiments are conducted with three robots under limited communication. The team travel budget and communication range are set to 300~m and 10~m in MP3D, and 500~m and 20~m in the UE campus environment, respectively. Results for each parameter setting are averaged over five runs.

\subsubsection{TSR Size} 
The TSR side length is varied from 1 to 6~m in MP3D
and the UE campus environment. As shown in Fig.~\ref{fig:parameter-sensitivity}(a),
higher recall is obtained at finer spatial scales of
1--2~m in MP3D and coarser scales of 3--4~m in the
campus environment. Increasing the TSR size from
1 to 4~m in the campus environment also reduces
communication volume by approximately 70\%.
Excessively fine TSRs may fragment spatially related
search evidence and increase information exchange
overhead, whereas overly coarse TSRs may obscure
differences in regional search value. The spatial
granularity should therefore be selected according
to the environmental structure, balancing evidence
aggregation, spatial discrimination, and communication
efficiency.

\subsubsection{Belief--Cost Weighting} 
\begin{figure}[!t]
\centering
\includegraphics[width=0.48\textwidth]{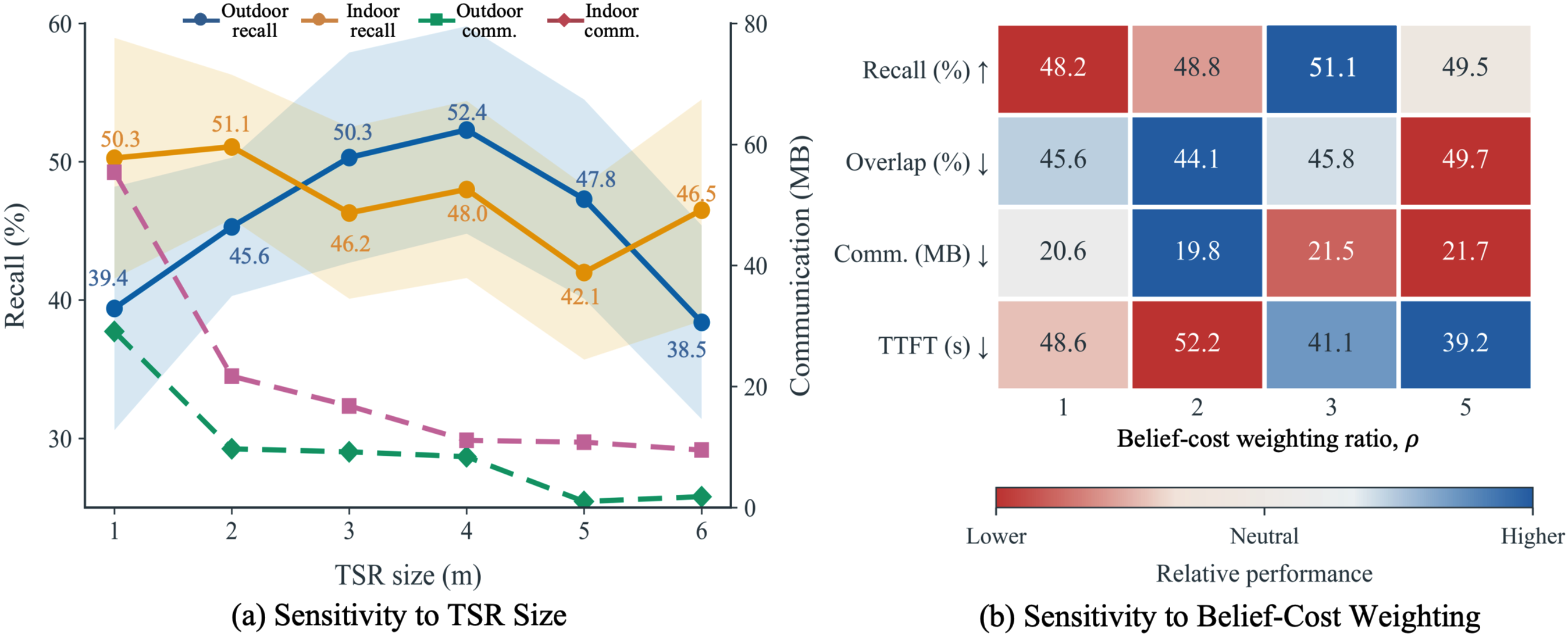}
\caption{Sensitivity of multi-instance search performance
to key parameters under limited communication.
(a) Effect of TSR size in the UE campus and MP3D environments.
(b) Effect of belief--cost weighting in MP3D.
Results are averaged over five runs for each parameter setting.
Shaded bands in (a) indicate standard deviations of recall.}
\label{fig:parameter-sensitivity}
\end{figure}

The relative influence of target belief and travel cost
is examined in MP3D by varying
$\rho = \lambda_p / \lambda_d$ over $\{1,2,3,5\}$,
while keeping $\lambda_d = 0.25$ and $\lambda_s = 0.5$
fixed. As shown in Fig.~\ref{fig:parameter-sensitivity}(b), increasing $\rho$
initially improves recall, whereas further emphasizing
target belief favors earlier first discovery at the expense of lower recall and increased search overlap.
This suggests that the weighting favorable for early
target discovery is not necessarily optimal for
persistent multi-instance search. While regional
beliefs guide robots toward promising search regions,
access costs and teammate commitments help maintain
the spatial complementarity of team search. Balancing
these factors is therefore important for converting
target-directed prioritization into sustained team
search benefits.

\subsection{Limitations of the Proposed Framework}
The informativeness of search evidence depends not only
on the extent of spatial exploration but also on the
observability of the queried target. In CoSeek, geometric
coverage serves as a practical proxy for accumulated
search exposure, without explicitly modeling
target-dependent visibility and observation uncertainty.
Consequently, similar levels of geometric coverage may
provide different degrees of evidence regarding target
presence, particularly in cluttered or partially
occluded environments. Incorporating target-aware
observation models into regional belief inference
could provide a more informative assessment of remaining
search prospects and support active viewpoint selection
and selective region revisitation.

CoSeek exploits communication opportunities encountered
during search without explicitly planning to establish
connectivity. Although previously exchanged search
information remains available across communication
interruptions, knowledge of teammates' search progress
and task commitments may become increasingly outdated
during prolonged disconnections. This becomes
particularly relevant in larger teams, where maintaining
complementary search requires accounting for more
interdependent search decisions. Predicting the evolving
search states of disconnected teammates and jointly
reasoning about the value of information exchange and
the cost of establishing communication could further
improve coordination under more restrictive communication
conditions.

\section{Conclusion}
This work addresses the problem of sustaining target-directed
and complementary multi-robot search under intermittent
communication. By maintaining persistent regional search
states, CoSeek enables target evidence acquired across time
and robots to continually inform belief revision and distributed
search allocation. Extensive experiments in
indoor and outdoor environments demonstrate improved target
discovery, reduced search redundancy, and favorable search
performance under limited communication. Real-world deployments
further demonstrate the feasibility of fully onboard search
and coordination under changing connectivity and team
membership. These findings suggest that effective multi-robot
target search can be sustained through the persistent
maintenance and coordinated use of task-relevant information,
without requiring globally consistent environmental
representations or continuous inter-robot connectivity.
Future work will investigate learning-based prediction of
disconnected teammates' evolving search states and intentions
under uncertainty, and the joint planning of search and
active communication by anticipating the value of information
exchange. Further efforts will explore scalable decentralized
coordination in larger environments and robot teams, particularly
the balance between parallel search benefits and communication
and coordination costs.

\bibliographystyle{IEEEtran}
\bibliography{references}

\end{document}